\documentclass{article} 
\usepackage{iclr2027_conference,times}

\usepackage{amsmath,amsfonts,bm}

\def\eqref#1{equation~\ref{#1}}

\def\1{\bm{1}}

\DeclareMathAlphabet{\mathsfit}{\encodingdefault}{\sfdefault}{m}{sl}
\SetMathAlphabet{\mathsfit}{bold}{\encodingdefault}{\sfdefault}{bx}{n}

\usepackage[utf8]{inputenc} 
\usepackage[T1]{fontenc}    
\usepackage{hyperref}       
\usepackage{url}            
\usepackage{booktabs}       
\usepackage{amsfonts}       
\usepackage{amsmath}
\usepackage{nicefrac}       
\usepackage{microtype}      
\usepackage{xcolor}         
\usepackage{marvosym}
\usepackage{multirow}
\usepackage{makecell}
\usepackage{colortbl}
\usepackage{pifont}   
\usepackage{array}
\usepackage{adjustbox}
\usepackage{tcolorbox}
\usepackage{xspace}
\usepackage{enumitem}
\usepackage{wrapfig}
\usepackage{soul}

\definecolor{iclrGreen}{RGB}{55,149,73}
\definecolor{iclrRed}{RGB}{195,10,10}

\newcolumntype{C}{>{\centering\arraybackslash}p{1.5cm}}

\newcommand{\cmark}{\textcolor{iclrGreen}{\ding{51}}}
\newcommand{\xmark}{\textcolor{iclrRed}{\ding{55}}}
\newcommand{\ours}{\textsc{ParaGen-Bench}\xspace}
\newcommand{\method}{\texttt{LPG}\xspace}

\title{\ours: A Benchmark for Neural Network Parameter Generation}

\author{
Chenjia Li$^{1}$, Ruiquan Huang$^{2}$, Yusen Zhang$^{3}$, Xi Li$^{4}$, Jiaqi Wang$^{1}$\textsuperscript{\Letter} \\
$^{1}$Auburn University \quad
$^{2}$University of Kentucky\\
$^{3}$Columbia University \quad
$^{4}$University of Alabama at Birmingham \\
\texttt{chl0045@auburn.edu}, \texttt{RuiquanHuang@uky.edu}, \texttt{yz5296@columbia.edu}\\ \texttt{xiliuab@uab.edu}, \texttt{jqwang@auburn.edu}
}

\iclrfinalcopy 
\begin{document}

\maketitle
\begin{abstract}
Neural network parameter generation is a paradigm of producing the trained weights of a target network through a learned generator. It has emerged as a new direction for acquiring model parameters beyond hand-designed algorithms and backpropagation. However, the field still lacks a benchmark that enables comprehensive and standardized comparison across existing methods and provides a systematic understanding of the current state of development.
To close this gap, we introduce \ours, the first benchmark for neural network parameter generation, covering image classification, text classification, image segmentation, reasoning, coding, multimodal understanding, and reinforcement learning. It comprises 44,000 trained checkpoints across 41 architectures and 29 datasets, each paired with 50 paraphrased prompts and structured metadata capturing training trajectories and hyperparameters.
We conduct a comprehensive evaluation of eleven representative methods spanning three paradigms: diffusion-based, hypernetwork-based, and large language model (LLM)-conditioned approaches. Results show that larger and more structurally complex target models exhibit greater performance gaps, parameter errors cause particularly severe downstream degradation in image segmentation and reinforcement learning, and gaps remain between generated and trained LoRA adapters across reasoning, coding, and multimodal tasks.
Finally, we propose simple yet effective LLM-instructed parameter generation (\method), a two-stage baseline that combines structure-aware weight tokenization with prompt-conditioned latent generation
\footnote{Code is available at
\url{https://github.com/ResurrectionV/ParaGen-Bench},
and the dataset is hosted at
\url{https://huggingface.co/datasets/AnonymousAuthorEE33/ParaGen-Bench}.}.

\end{abstract}
\section{Introduction}
\label{sec:intro}

Neural network parameter generation has emerged as a new paradigm that treats model parameters as a generative modality~\citep{wang2026position,wslearning}, shifting from gradient-based training toward direct generation.
Recent parameter generation methods have demonstrated the potential of this paradigm across several dimensions.
Parameter generation amortizes the cost of task-specific model training. Conventional approaches require training a separate neural network for each task through iterative gradient-based optimization, whereas a generator is trained once on a population of models and produces parameters for a new task without iterative optimization~\citep{t2l,dnd}.
Beyond efficiency, recent studies suggest that generated parameters have the potential to achieve performance comparable to, or even better than, the trained models used to learn the parameter distribution~\citep{pdiff,rpg}.
Moreover, parameter generation can specialize a large language model (LLM) for a target task directly from a natural language description~\citep{t2l,loragen}.
%

Despite this rapid progress, the evaluation of parameter generation remains fragmented and insufficient. Existing methods are typically studied under different target architectures, task domains, conditioning types, and evaluation protocols, making direct comparison difficult.
Existing model-zoo and checkpoint datasets~\citep{cnnzoo,modelzoo,gptcheckpoints,vitzoo,lotsoflora} have provided important resources for studying neural network parameters, but their coverage and scope remain limited. 
Most existing resources focus on a single task domain or a small number of model architectures, providing limited coverage across tasks, model structures, and generation targets.
These limitations make it challenging to assess the overall progress of parameter generation, identify where current methods fail, and compare different methods on equal footing.
Therefore, \emph{a substantially more diverse benchmark is needed to make the capabilities of current parameter generation methods systematically measurable and comparable}.

\noindent\textbf{The First Neural Network Generation Benchmark.}
To fill this critical gap, we introduce the \emph{\ul{first}}, \emph{\ul{comprehensive}}, and \emph{\ul{parameter-centric}} neural network parameter generation benchmark \ours. \ours (Table~\ref{table:dataset_comparison}) comprises 44,000 trained checkpoints spanning 41 architectures and 29 datasets across seven task domains: image classification (IC), text classification (TC), image segmentation (IS), reinforcement learning (RL), and LoRA adaptation (LA) including mathematical reasoning, code generation, and multimodal understanding. Each checkpoint is paired with \textbf{50} 
\begin{wraptable}{r}{0.65\textwidth}
\vspace{-6mm}
\caption{Comparison of \ours and existing related model zoos. D1, D2, and D3 denote the architectures, training trajectories, and training metadata.}
\label{table:dataset_comparison}
\centering
\resizebox{\linewidth}{!}{
\begin{tabular}{l|c|c|ccccc|ccc}
\toprule
\multirow{2}{*}{\textbf{Benchmark}} 
& \multirow{2}{*}{\textbf{Year}}
& \multirow{2}{*}{\textbf{\# Ckpts}}
& \multicolumn{5}{c|}{\textbf{Task}}
& \multicolumn{3}{c}{\textbf{Diversity}} \\
\cline{4-8}\cline{9-11}
& 
& 
& IC & IS & TC & RL & LA
& \makecell{\# D1} & D2 & D3 \\
\hline
\rowcolor{gray!5}
Small CNN Zoo \cite{cnnzoo} & 2021 & 120K
& \cmark & \xmark & \xmark & \xmark & \xmark
& 1 & \xmark & \cmark \\
G.pt Datasets \cite{gptcheckpoints} & 2022 & 23M
& \cmark & \xmark & \xmark & \cmark & \xmark
& 3 & \cmark & \cmark \\
\rowcolor{gray!5}
Model Zoos \cite{modelzoo} & 2022 & 2.6M
& \cmark & \xmark & \xmark & \xmark & \xmark
& 3 & \cmark & \cmark \\
Lots-of-LoRAs \cite{lotsoflora} & 2025 & 1.3K
& \xmark & \xmark & \xmark & \xmark & \cmark
& 1 & \xmark & \xmark \\
\rowcolor{gray!5}
ViT Model Zoo \cite{vitzoo} & 2025 & 250
& \cmark & \xmark & \xmark & \xmark & \xmark
& 1 & \cmark & \cmark \\
\rowcolor{blue!15}
\textbf{\ours (Ours)} & 2026 & 44K
& \cmark & \cmark & \cmark & \cmark & \cmark
& 41 & \cmark & \cmark \\
\bottomrule
\end{tabular}
}
\vspace{-3mm}
\end{wraptable}
paraphrased natural-language prompts and structured metadata capturing training trajectories and hyperparameters. 
This broad coverage enables evaluation across different task domains, model architectures, and generation targets, exposing where current parameter generation methods succeed and where they fail.
It further enables direct comparison of different methods under the same target models and downstream evaluation, avoiding confounding factors from differences in target performance, model architecture, and evaluation settings across prior studies.

\noindent\textbf{Limitation of Current Methods.}
Existing parameter generation methods are often designed for specific conditioning inputs, parameter forms, or target architectures, which limits their applicability across different generation settings. For example, T2L generates LoRA adapters from natural-language task descriptions, whereas D2NWG relies on data samples to generate full model parameters.
In addition, existing methods are typically evaluated under different datasets, target models, trained-model performance, and evaluation protocols, leaving their relative strengths unclear under a unified setting.
Evaluation on \ours further reveals clear limitations across different task settings.
In classification, current methods struggle with large target models and architectures with more diverse layer types, with several methods reaching near-random performance.
In image segmentation and reinforcement learning, current methods struggle to reliably generate parameters for functionally sensitive models, where small parameter errors can cause large downstream performance drops.
In LoRA generation, current methods do not consistently recover trained-adapter performance across reasoning, coding, and multimodal tasks.

\noindent\textbf{A Simple yet Effective Baseline.} Based on this benchmark, we further propose a simple yet effective baseline to serve as a standard method, LLM-instructed parameter generation (\method). In the first stage, \method trains a variational autoencoder over structure-aware tokenized weight sequences. In the second stage, a lightweight MLP projector is trained to map prompt embeddings extracted from a frozen LLM into the VAE latent space. While maintaining its simplicity and versatility, \method works well as a reference baseline on \ours. To sum up, the contributions of this work are threefold:

\vspace{-1mm}
\begin{itemize}[leftmargin=8pt,itemsep=-0.1mm, topsep=0.1mm]

\item We introduce \ours, the first comprehensive benchmark for neural network parameter generation, covering \textbf{seven} task domains, \textbf{41} architectures, \textbf{29} datasets, and \textbf{44,000} trained checkpoints paired with natural-language prompts and structured metadata shown in Figure~\ref{fig:overview}. Furthermore, we unify previously fragmented parameter generation evaluations across tasks, model architectures, and generation targets under a common benchmark setting.

\item We conduct a systematic empirical study of eleven representative methods spanning diffusion-based, hypernetwork-based, and LLM-based generators, showing clear limitations on larger models and architectures with diverse layer types, strong sensitivity to parameter errors in image segmentation and reinforcement learning, and consistent performance gaps in LoRA-based LLM adaptation across mathematical reasoning, code generation, and multimodal understanding.

\item We propose \method, a simple yet effective two-stage baseline serving as a reference point on \ours. \method combines structure-aware weight tokenization with prompt-conditioned latent generation and \method achieves performance comparable to existing generation models.

\end{itemize}

\section{Related Work}
\label{sec:related}

\noindent\textbf{Related Model Zoos.} Existing model zoo datasets focus on narrow slices of the weight space. Small CNN Zoo~\citep{cnnzoo} provides 120K checkpoints but is limited to a single CNN architecture on image classification. Model Zoos~\citep{modelzoo} scales to 2.6M checkpoints with training trajectories across three architectures, but still covers only image classification. ViT Model Zoo~\citep{vitzoo} offers 250 ViT checkpoints with rich metadata but again within a single architecture family. G.pt Checkpoints~\citep{gptcheckpoints} is the largest at 23M checkpoints and the only dataset to include RL, but its architectures are restricted to simple CNNs and MLPs. Lots-of-LoRAs~\citep{lotsoflora} provides 1.3K LoRA adapters for language tasks, but all share a single Mistral-7B base model. None of these datasets spans more than 2 task domains or offers meaningful architecture diversity, making it impossible to evaluate generation methods under domain shifts or architecture scaling. \ours closes this gap with 44K checkpoints across 41 architectures and seven task domains, as summarized in Table~\ref{table:dataset_comparison}.

\vspace{-1mm}

\noindent\textbf{Neural Network Parameter Generation.} Recent neural network parameter generation methods adopt several generation paradigms: diffusion-based approaches generate weights through iterative denoising~\citep{pdiff,condpdiff,dnnwg,oral,rpg,loragen}, autoregressive methods synthesize weight tokens sequentially~\citep{igpg}, 
hypernetworks produce weights in a single forward pass~\citep{hypernetworks,hypergan,hypertransformer,hypertuning,sane,t2l,dnd}, including graph hypernetworks that predict parameters for arbitrary computational graphs~\citep{ghn2,ghn3,zhou2025logah,tal} and PorTAL that ports LoRA adapters across base LLMs~\citep{portal2026ramplabs,portal},
and LLM-conditioned methods leverage language models as the generation backbone~\citep{neurogen,lora-gen}.
Alongside these methodological advances, parameter generation has evolved from unconditional generation toward personalized parameter generation~\citep{tina} guided by natural-language requests. Existing methods have shown that parameter generation is feasible in selected settings, but their effectiveness beyond these settings remains unclear. Moreover, existing approaches are often restricted to particular datasets or tasks. Additionally, differences in training data, target architecture, target model performance, and evaluation protocol further hinder systematic comparison across methods.


\section{\ours}
\label{sec:method}
In this section, we introduce the problem definition (subsection \ref{sec:problem_definition}), construction of \ours (subsection \ref{sec:construction}), and the proposed \method baseline (subsection \ref{sec: proposed baseline}).

\subsection{Problem Definition}
\label{sec:problem_definition}
%

\begin{figure*}[t!]
    \centering
    \includegraphics[width=\linewidth]{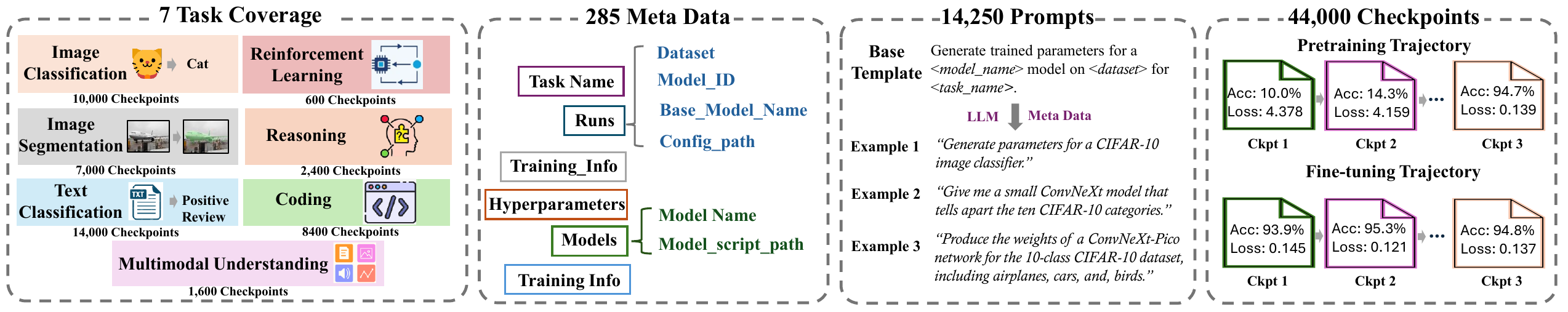}
    \caption{Overview of our proposed benchmark \ours.}
    \label{fig:overview}
\end{figure*}

We define neural network parameter generation as the task of producing parameters for a target model. Each entry in \ours is formalized as a tuple of six components:  
$\mathcal{E} = (\mathcal{D},\, \mathcal{A},\, \mathcal{C},\, \mathcal{I},\, \theta,\, \mathcal{P})$,
where $\mathcal{D}$ identifies the training data source, including the dataset name, task domain, and data split. $\mathcal{A}$ specifies the target architecture, including its layer configuration, parameter count, and source. $\mathcal{C}$ records the training configuration such as learning rate, batch size, optimizer, and random seed. $\mathcal{I}$ stores training metadata including losses, validation metrics, and parameter statistics. $\theta$ denotes the trained parameters of $\mathcal{A}$.  $\mathcal{P} = \{p_j\}_{j=1}^{M}$ denotes a set of $M$ natural-language instructions describing the task and target architectures.  Parameter generator $\mathcal{G}$ uses selected components of $\mathcal{E}$ to produce generated parameters $\hat{\theta}$ for the target architecture $\mathcal{A}$. 

\subsection{\ours Construction}\label{sec:construction}
%
In this subsection, we present how to construct our proposed \ours including data structure, tasks and datasets, pipeline, prompt annotation, and quality assurance. More details can be found in Appendix~\ref{app:benchmark_construction}.

\noindent\textbf{Construction Principles.} %
\ours is designed around three principles. First, it spans diverse task domains, model architectures, and generation targets, enabling systematic diagnosis of where current parameter generation methods succeed and fail. Second, each checkpoint pool is constructed from converged models with verified downstream performance, ensuring that the collected checkpoints form a reliable target parameter distribution. Third, each checkpoint is accompanied by structured metadata that records its training configuration, optimization trajectory, and downstream performance, enabling traceable analysis and retrieval of checkpoints with specific properties.

\noindent\textbf{Tasks, Dataset, and Architecture Selection.} 
We select seven task domains comprising five image classification datasets, five text classification datasets, five image segmentation datasets, four mathematical reasoning datasets, three code generation datasets, four multimodal understanding datasets, and three reinforcement learning environments (Table~\ref{tab:coverage}). Within each domain, we pair these datasets with multiple target architectures spanning different model scales and architecture families. These selections result in 29 datasets, 41 architectures, and 285 architecture--dataset covering both full-parameter and LoRA generation.

\begin{figure}[t!]
    \centering
    \includegraphics[width=1\linewidth]{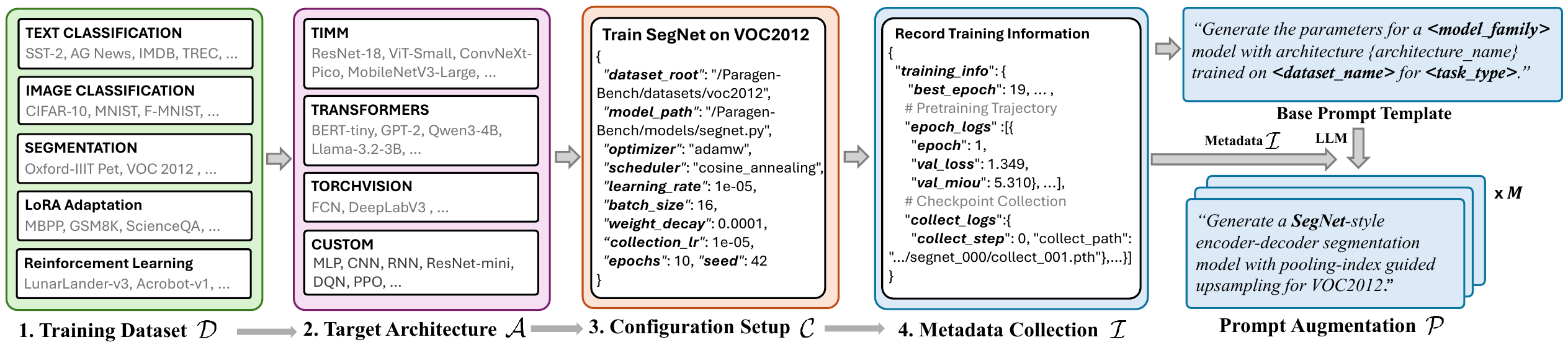}
    \vspace{-6mm}
    \caption{Overview of the construction pipeline and examples.}
    \vspace{-6mm}
    \label{fig:dataset_construction}
\end{figure}

\noindent\textbf{Construction Pipeline.} 
Figure~\ref{fig:dataset_construction} shows the \ours construction pipeline. For each architecture--dataset pair, we first initialize the corresponding metadata entry with the dataset, target architecture, and training configuration. We then train the target model to convergence and continue optimization from the converged checkpoint using a new optimizer and a learning rate selected for that pair. During collection, we record the training hyperparameters, loss and validation trajectories, downstream performance, and parameter statistics for each checkpoint. We collect 200 consecutive checkpoints for image classification, text classification, and image segmentation, and 100 checkpoints for mathematical reasoning, code generation, multimodal understanding, and reinforcement learning. Each architecture--dataset pair is then annotated with a prompt set $\mathcal{P}$ as described below.

\noindent\textbf{Prompt Annotation.}
We construct a set of $M$ natural-language instructions for each architecture-dataset pair. Starting from a base template populated with model and dataset metadata (see the \textbf{Prompt} example in Figure~\ref{fig:overview}), we query Qwen3-VL-32B-Instruct~\citep{qwen3vl} to generate diverse variations along three controlled axes: \textit{architecture specificity}, ranging from abstract model references to detailed descriptions; \textit{task granularity}, ranging from generic descriptions to specific expected behaviors; and \textit{user intent}, ranging from direct requests to descriptive framing. The resulting prompt set is stored as $\mathcal{P}=\{p_j\}_{j=1}^{M}$.

\noindent\textbf{Quality Assurance.}
We perform quality control on both checkpoint pools and prompt annotations. Checkpoint quality is verified in two stages. First, each target model is trained to convergence, and the checkpoint with the best validation performance is selected as the trained model. 
Second, we require the standard deviation of the downstream performance within each collected checkpoint pool to remain below two percentage points of the task metric.
For prompts, we remove near-duplicate instructions using sentence-embedding cosine similarity and randomly sample 10 prompts from each architecture--dataset pair for human verification of consistency with the corresponding task, dataset, and target architecture.

\noindent\textbf{Data Release.}
For each architecture--dataset pair, the 50 prompts are split into 30 training, 10 validation, and 10 test prompts for prompt-conditioned methods. We release the corresponding checkpoint pool, metadata, and prompt annotations through a public Hugging Face dataset.\footnote{ \url{https://huggingface.co/datasets/AnonymousAuthorEE33/ParaGen-Bench}}

\begin{wrapfigure}{r}{0.46\textwidth}
  \centering
  \includegraphics[width=0.42\textwidth]{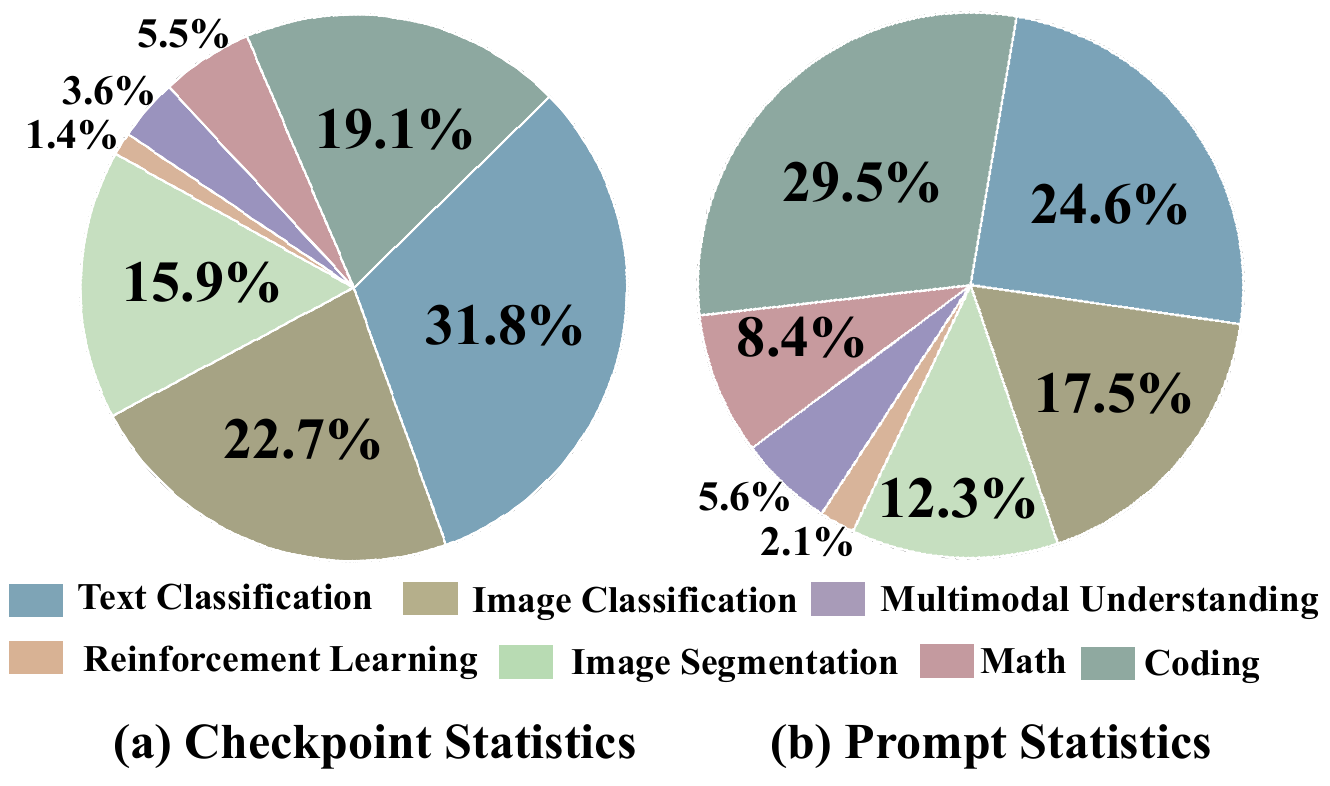}
  \vspace{-2mm}
  \caption{Statistics of checkpoints and prompts across seven task domains.}
  \label{fig:stats_revised}
  \vspace{-2mm}
\end{wrapfigure}

\vspace{1mm}
\noindent\textbf{Data Analysis.}
Figure~\ref{fig:stats_revised} summarizes the distribution of 44,000 checkpoints and 14,250 prompt  annotations across seven task domains. The benchmark contains 10,000 (22.7\%) checkpoints for image classification, 14,000 (31.8\%) for text classification, 7,000 (15.9\%) for image segmentation, 2,400 (5.5\%) for mathematical reasoning, 8,400 (19.1\%) for code generation, 1,600 (3.6\%) for multimodal understanding, and 600 (1.4\%) for reinforcement learning. The corresponding prompt annotations are 2,500 (17.5\%), 3,500 (24.6\%), 1,750 (12.3\%), 1,200 (8.4\%), 4,200 (29.5\%), 800 (5.6\%), and 300 (2.1\%), respectively. Each architecture--dataset pair is associated with 50 natural-language prompts, resulting in 14,250 prompt annotations across 285 architecture--dataset pairs.

%
\subsection{Proposed Baseline: \method} 
\label{sec: proposed baseline}

In this subsection, we introduce our proposed simple yet effective \method consisting of three stages:  preprocessing, training, and inference.

\noindent\textbf{Preprocessing.}
We prepare each training pair by sampling a prompt $p_j \in \mathcal{P}$ as input and tokenizing the target parameters $\theta$ as output. Following RPG~\citep{rpg}, we first apply per-key z-score normalization to $\theta$, then flatten each tensor independently and split it into fixed-size chunks, yielding weight tokens $\mathbf{W}$. Each token in $\mathbf{W}$ is augmented with a hierarchical positional embedding that captures its layer, module, tensor, and chunk position.

\noindent\textbf{Training Stage 1.}
The first stage trains a VAE~\citep{vae} over tokenized checkpoint weights. Given weight tokens $\mathbf{W}$, the encoder produces $\mathrm{Enc}(\mathbf{z}\mid\mathbf{W})=\mathcal{N}(\boldsymbol{\mu},\boldsymbol{\sigma}^2)$, and the decoder reconstructs $\hat{\mathbf{W}}=\mathrm{Dec}(\mathbf{z})$. The optimization loss is the sum of a reconstruction loss and a KL regularizer:
\begin{equation}
    \mathcal{L}_{\mathrm{VAE}}
    =
    \|\mathbf{W}-\hat{\mathbf{W}}\|_2^2
    +
    \beta\ \mathrm{KL}\left(
    \mathrm{Enc}(\mathbf{z}\mid\mathbf{W})\,\|\,\mathcal{N}(0,I)
    \right),
\end{equation}
where $\beta$ is the hyperparameter to control the KL weight. This optimization process learns a compact weight latent space while keeping the prior easy to sample from.

\noindent\textbf{Training Stage 2.}
The second stage maps the prompt to the VAE latent space. First, given a prompt $p_j \in \mathcal{P}$ and optional data samples when available, we encode it with an LLM to obtain a conditioning embedding $\mathbf{h}_j$. With the LLM and the VAE decoder frozen, we only train a lightweight MLP projector to predict a latent Gaussian $(\hat{\boldsymbol{\mu}},\hat{\boldsymbol{\sigma}})=\mathrm{Proj}(\mathbf{h}_j)$ by minimizing:
\begin{equation}
    \mathcal{L}_{\mathrm{proj}}
    =
    \|\mathbf{W}-\mathrm{Dec}(\hat{\boldsymbol{\mu}})\|_2^2
    +
    \gamma\,\mathrm{KL}\!\left(
    \mathcal{N}(\hat{\boldsymbol{\mu}},\hat{\boldsymbol{\sigma}}^2)
    \,\|\,
    \mathrm{Enc}(\mathbf{z}\mid\mathbf{W})
    \right),
\end{equation}
where $\mathrm{Enc}(\mathbf{z}\mid\mathbf{W})$ is the posterior from the frozen VAE encoder trained in Stage 1 and $\gamma$ is the hyperparameter. The first term $\|\mathbf{W}-\mathrm{Dec}(\hat{\boldsymbol{\mu}})\|_2^2$ encourages the decoded weights to match the target checkpoint, whereas the second term aligns the projected distribution with the VAE posterior of the same checkpoint.

\noindent\textbf{Inference.}
At inference time, we encode an unseen prompt $p$, optionally augmented with representative data samples when available, with the frozen LLM to obtain the conditioning embedding $\mathbf{\mathbf{h}}$. The projector predicts $(\hat{\boldsymbol{\mu}},\hat{\boldsymbol{\sigma}})=\mathrm{Proj}(\mathbf{h})$, from which we sample $\mathbf{z}\sim\mathcal{N}(\hat{\boldsymbol{\mu}},\hat{\boldsymbol{\sigma}}^2)$. The decoder produces a generated weight-token sequence $\hat{\mathbf{W}}=\mathrm{Dec}(\mathbf{z})$, which is reassembled into parameter tensors and denormalized using the stored per-key statistics to recover the parameters $\hat{\theta}$.

\section{Experiments}
\label{sec:experiments}

Our experiment design on \ours covers a broad spectrum: from the task perspective, ranging 
from classic tasks such as classification (\S~\ref{sec:classification}), segmentation(\S~\ref{sec:img_segmentation}), to recent advanced 
settings including mathematical reasoning, code generation, multitask 
multimodal understanding (\S~\ref{sec:multi}), and reinforcement learning(\S~\ref{sec:RL}); from the target model 
perspective, spanning full neural networks trained from scratch to LoRA 
adapters of large language and vision-language models.

\vspace{-2mm}
\subsection{Experimental Setup}

We evaluate ten recent representative parameter generation baselines and one weight-space programming (WSP)~\citep{takehi2026weightspace} baseline with GPT-6 Astra, along with our proposed method \method, on the tasks and datasets detailed in \S~\ref{sec:construction}, and categorize the eleven baselines into three paradigms:


\begin{itemize}[leftmargin=8pt, itemsep=1pt, topsep=1pt]

\item Diffusion-based methods generate weights through iterative denoising, including P-Diff~\cite{pdiff}, RPG~\cite{rpg}, D2NWG~\cite{dnnwg}, TINA~\cite{tina}, and LoRAGen~\cite{loragen};

\item  
Hypernetwork-based methods generate weights in a single forward pass, including SANE~\citep{sane}, HyperTransformer~\citep{hypertransformer}, DnD~\citep{dnd}, and T2L~\citep{t2l};

\item LLM-conditioned methods either use language-model representations as conditioning inputs or use the reasoning capability of LLMs to read and write the target weights directly, including NeuroGen~\citep{neurogen} and WSP~\citep{takehi2026weightspace}.
%

\end{itemize}

\subsection{Evaluation on Classification Task}\label{sec:classification}

\noindent\textbf{Evaluation on Image Classification.} Table~\ref{tab:paramgen_cls} reports image classification accuracy on CIFAR-10 and TinyImageNet. On targets below 0.3M parameters, most methods generate usable weights close to the trained models. At MobileNetV3 with 4.2M parameters, P-Diff, D2NWG, TINA, SANE, and NeuroGen collapse to near-random accuracy. RPG reaches 89.80\% and \method reaches 90.32\%. On the TinyImageNet targets with 11M to 28M parameters, RPG is the only method that produces usable weights, and a large gap to the trained models remains. 
Two factors explain this pattern. 
Firstly, scaling to larger targets increases the dimensionality of the generation problem. P-Diff and NeuroGen output one flattened vector whose length equals the parameter count, and D2NWG does the same under the model-wise vectorization used here. TINA and SANE split the weights into tokens but still model the full token sequence together.
The second is the structure of the target. MobileNetV3 contains depthwise convolutions and BatchNorm running statistics, whose value ranges differ from standard layer weights and cannot be recovered accurately by a generator that applies the same normalization to every value.
\emph{Methods that generate the whole weight vector at once fail as the target grows or contains BatchNorm and depthwise layers, and RPG's recurrent design remains effective at larger scales because it generates the weights step by step with a fixed token width.}

\vspace{-4mm}
\begin{table*}[h!]
\centering
\caption{Full Parameter generation on image and text classification. Top-1 accuracy (\%, $\uparrow$), mean $\pm$ std over 5 training seeds and 10 generations per seed. \textbf{T1}: diffusion-based; \textbf{T2}: hypernet-based; \textbf{T3}: LLM-conditioned. \textbf{n.s.}: not scalable. \ding{55}: structurally incompatible. \textbf{Bold} and \underline{underline} mark the best and second-best among generation methods. \emph{Existing methods show two consistent limitations: 
(1) performance gaps increase on larger target models, and 
(2) architectures with more diverse layer types are more difficult to generate.} }
\label{tab:paramgen_cls}
\setlength{\tabcolsep}{3pt}
\renewcommand{\arraystretch}{1.15}
\begin{adjustbox}{max width=\textwidth}
\begin{tabular}{c l ccccccc c ccccccc}
\toprule
& & \multicolumn{7}{c}{\textbf{Image Classification}}
&
& \multicolumn{7}{c}{\textbf{Text Classification}} \\
\cmidrule(lr){3-9}\cmidrule(lr){11-17}
& \multirow{2}{*}{\textbf{Method}}
& \multicolumn{4}{c}{CIFAR-10} 
& \multicolumn{3}{c}{TinyImageNet}
&
& \multicolumn{4}{c}{SST-2} 
& \multicolumn{3}{c}{GoEmotions} \\
\cmidrule(lr){3-6}\cmidrule(lr){7-9}\cmidrule(lr){11-14}\cmidrule(lr){15-17}
& & CNN & ResNet & ViT & MNV3
& RN18 & MNV4 & CNX-T
&
& MLP & RNN & Trans. & BERT
& ELE & DBv3 & DRB \\
\midrule
\rowcolor{gray!10}
& Params (M)
& 0.003 & 0.172 & 0.268 & 4.215
& 11.27 & 21.85 & 27.97
&
& 0.008 & 0.008 & 0.794 & 3.225
& 9.65 & 21.65 & 43.14 \\
\rowcolor{gray!10}
& Trained Model
& 48.46 & 81.64 & 80.63 & 94.38
& 49.85 & 52.09 & 85.57
&
& 81.42 & 81.19 & 81.77 & 84.40
& 56.13 & 56.41 & 57.81 \\
\midrule

\multirow{4}{*}{\rotatebox[origin=c]{90}{\textbf{\textsc{T1}}}}
& P-Diff 
& 48.52{\tiny$\pm$\,0.18}   & 75.45{\tiny$\pm$\,2.52}   & \textbf{80.28{\tiny$\pm$\,0.07}}   & 10.57{\tiny$\pm$\,0.00}
& 0.50{\tiny$\pm$\,0.00}   & 0.50{\tiny$\pm$\,0.00}   & 0.50{\tiny$\pm$\,0.00}
&
& 81.02{\tiny$\pm$\,0.19}   & \textbf{82.12{\tiny$\pm$\,0.29}}   & 79.21{\tiny$\pm$\,0.32}   & 49.08{\tiny$\pm$\,0.00}
& 0.00{\tiny$\pm$\,0.00}   & 0.00{\tiny$\pm$\,0.00}   & 0.00{\tiny$\pm$\,0.00} \\

& RPG
& \underline{48.66{\tiny$\pm$\,0.20}}   & 72.76{\tiny$\pm$\,3.72}   & 70.13{\tiny$\pm$\,0.16}   & \underline{89.80{\tiny$\pm$\,3.49}}
& \textbf{43.99{\tiny$\pm$\,4.96}}   & \textbf{36.25{\tiny$\pm$\,0.53}}   & \textbf{74.74{\tiny$\pm$\,0.28}}
&
& 81.18{\tiny$\pm$\,0.28}   & 80.49{\tiny$\pm$\,0.35}   & \underline{80.43{\tiny$\pm$\,0.27}}   & \underline{83.86{\tiny$\pm$\,0.46}}
& \textbf{55.44{\tiny$\pm$\,0.18}}   & \textbf{55.94{\tiny$\pm$\,0.53}}   & \textbf{52.84{\tiny$\pm$\,0.29}} \\

& D2NWG
& \textbf{48.91{\tiny$\pm$\,0.34}}   & 75.06{\tiny$\pm$\,1.74}   & 79.36{\tiny$\pm$\,0.63}   & 10.00{\tiny$\pm$\,0.00}
& 0.50{\tiny$\pm$\,0.00}   & 0.50{\tiny$\pm$\,0.00}   & 0.50{\tiny$\pm$\,0.00}
&
& 81.18{\tiny$\pm$\,0.17}   & 81.00{\tiny$\pm$\,0.08}   & 64.05{\tiny$\pm$\,10.51}   & 49.89{\tiny$\pm$\,0.83}
& 9.83{\tiny$\pm$\,2.73}   & 4.28{\tiny$\pm$\,1.57}   & 7.10{\tiny$\pm$\,2.07} \\

& TINA
& 46.79{\tiny$\pm$\,0.02}   & \underline{78.74{\tiny$\pm$\,0.05}}   & \underline{80.25{\tiny$\pm$\,0.01}}   & 12.58{\tiny$\pm$\,1.17}
& 0.50{\tiny$\pm$\,0.00}   & 0.50{\tiny$\pm$\,0.00}   & 0.50{\tiny$\pm$\,0.00}
&
& 80.77{\tiny$\pm$\,0.03}   & 81.25{\tiny$\pm$\,0.05}   & \textbf{81.35{\tiny$\pm$\,0.05}}   & 64.18{\tiny$\pm$\,0.06}
& 2.07{\tiny$\pm$\,2.32}   & 4.90{\tiny$\pm$\,0.95}   & 6.87{\tiny$\pm$\,1.89} \\
\midrule

\multirow{2}{*}{\rotatebox[origin=c]{90}{\textbf{\textsc{T2}}}}
& SANE
& 47.27{\tiny$\pm$\,0.98}   & 49.55{\tiny$\pm$\,17.31}   & 64.44{\tiny$\pm$\,1.25}   & 11.72{\tiny$\pm$\,1.57}
& 0.50{\tiny$\pm$\,0.00}   & 0.50{\tiny$\pm$\,0.00}   & 0.49{\tiny$\pm$\,0.03}
&
& \textbf{81.24{\tiny$\pm$\,0.35}}   & 81.42{\tiny$\pm$\,0.55}   & 78.43{\tiny$\pm$\,0.50}   & 78.12{\tiny$\pm$\,1.86}
& 0.58{\tiny$\pm$\,0.88}   & 5.41{\tiny$\pm$\,3.42}   & 6.44{\tiny$\pm$\,2.22} \\

& HyperTrans.
& 44.28{\tiny$\pm$\,2.74}   & 76.91{\tiny$\pm$\,0.44}   & \textbf{n.s.}   & \textbf{n.s.}
& \textbf{n.s.}   & \textbf{n.s.}   & \textbf{n.s.}
&
& \ding{55} & \ding{55} & \ding{55} & \ding{55}
& \ding{55} & \ding{55} & \ding{55} \\
\midrule

\multirow{3}{*}{\rotatebox[origin=c]{90}{\textbf{\textsc{T3}}}}
& NeuroGen
& 48.25{\tiny$\pm$\,0.09}   & 10.00{\tiny$\pm$\,0.00}   & 70.27{\tiny$\pm$\,0.15}   & 10.00{\tiny$\pm$\,0.00}
& 0.48{\tiny$\pm$\,0.30}   & 0.50{\tiny$\pm$\,0.00}   & 0.47{\tiny$\pm$\,0.30}
&
& \underline{81.19{\tiny$\pm$\,0.03}}   & \underline{81.69{\tiny$\pm$\,0.08}}   & 29.14{\tiny$\pm$\,0.37}   & 56.87{\tiny$\pm$\,0.14}
& 0.00{\tiny$\pm$\,0.00}   & 0.00{\tiny$\pm$\,0.00}   & 0.00{\tiny$\pm$\,0.00}\\

& WSP (GPT-6 Astra)
& 30.52{\tiny$\pm$\,1.19}
& 34.41{\tiny$\pm$\,1.70}
& 34.55{\tiny$\pm$\,2.16}
& 31.69{\tiny$\pm$\,2.83}
& \underline{2.73{\tiny$\pm$\,0.57}}
& \underline{2.56{\tiny$\pm$\,0.30}}
& \underline{2.72{\tiny$\pm$\,0.22}}
&
& 78.62{\tiny$\pm$\,1.32}
& 79.86{\tiny$\pm$\,0.71}
& 79.01{\tiny$\pm$\,1.00}
& 79.82{\tiny$\pm$\,1.15}
& \underline{53.83{\tiny$\pm$\,0.15}}
& \underline{52.86{\tiny$\pm$\,0.14}}
& \underline{52.20{\tiny$\pm$\,0.26}} \\

& \cellcolor{blue!12} \method
& \cellcolor{blue!12}48.21{\tiny$\pm$\,0.14}   & \cellcolor{blue!12}\textbf{79.47{\tiny$\pm$\,2.39}}   & \cellcolor{blue!12}79.44{\tiny$\pm$\,0.20}   & \cellcolor{blue!12}\textbf{90.32{\tiny$\pm$\,3.82}}
& \cellcolor{blue!12}0.50{\tiny$\pm$\,0.00}   & \cellcolor{blue!12}0.50{\tiny$\pm$\,0.00}   & \cellcolor{blue!12}0.50{\tiny$\pm$\,0.00}
& \cellcolor{blue!12}
& \cellcolor{blue!12}80.34{\tiny$\pm$\,0.14}   & \cellcolor{blue!12}78.34{\tiny$\pm$\,0.14}   & \cellcolor{blue!12}80.09{\tiny$\pm$\,0.21}   & \cellcolor{blue!12}\textbf{84.17{\tiny$\pm$\,0.36}}
& \cellcolor{blue!12}9.27{\tiny$\pm$\,0.00}   & \cellcolor{blue!12}8.19{\tiny$\pm$\,0.00}   & \cellcolor{blue!12}5.28{\tiny$\pm$\,0.00} \\

\bottomrule
\end{tabular}
\end{adjustbox}
\end{table*}


\noindent\textbf{Evaluation on Text Classification.}
Table~\ref{tab:paramgen_cls} reports text classification results on SST-2 and GoEmotions. On SST-2, most methods generate usable weights for targets up to the 3.2M-parameter BERT-tiny, and \method reaches 84.17\% against 84.40\% for the trained model. On GoEmotions with 9.7M to 43M parameters, RPG and WSP are the only methods that produce usable weights, with 55.44\%, 55.94\%, and 52.84\% for RPG and 53.83\%, 52.86\%, and 52.20\% for WSP against 56.13\%, 56.41\%, and 57.81\% for the trained models. The comparison between BERT-tiny and MobileNetV3 separates the effect of structure from that of size. The two targets have similar parameter counts of 3.2M and 4.2M. SANE reaches 78.12\% on BERT-tiny and 11.72\% on MobileNetV3, and TINA reaches 64.18\% and 12.58\%. This is because BERT-tiny has a more uniform parameter structure than MobileNetV3 and does not contain BatchNorm statistics or depthwise convolutions. \emph{Targets built from a single layer type are easier to generate than targets of the same size with mixed layer types, and the scale limit observed on image classification also applies to text classification.}

%
\begin{table*}[h!]
\centering
\caption{Parameter generation on image segmentation. Mean IoU (\%, $\uparrow$), mean $\pm$ std over 5 training seeds and 10 generations per seed. \textbf{n.s.}: not scalable. \ding{55}: structurally incompatible. \textbf{Bold} and \underline{underline} mark the best and second-best among generation methods. \emph{Small parameter errors can lead to large performance drops in image segmentation. At similar parameter scales, segmentation shows substantially larger gaps than classification.}}
\label{tab:paramgen_seg}
\setlength{\tabcolsep}{6pt}
\renewcommand{\arraystretch}{1.15}
\begin{adjustbox}{max width=\textwidth}
\begin{tabular}{c l ccc ccc ccc}
\toprule
& \multirow{2}{*}{\textbf{Method}}
& \multicolumn{3}{c}{\textbf{Oxford-IIIT Pet}}
& \multicolumn{3}{c}{\textbf{ISIC2018}}
& \multicolumn{3}{c}{\textbf{VOC2012}} \\
\cmidrule(lr){3-5}\cmidrule(lr){6-8}\cmidrule(lr){9-11}
& & UNet & MNV3 & ViT
& UNet & MNV3 & SegNet
& SegF & FCN & DLV3 \\
\midrule
\rowcolor{gray!10}
& Params (M)
& 0.227 & 0.291 & 1.245 & 0.227 & 0.291 & 0.787
& 27.36 & 33.01 & 39.70 \\
\rowcolor{gray!10}
& Trained Model
& 56.41 & 70.39 & 65.74 & 74.10 & 86.57 & 79.34
& 67.96 & 61.14 & 66.50 \\
\midrule

\multirow{4}{*}{\rotatebox[origin=c]{90}{\textbf{\textsc{T1}}}}
& P-Diff 
& 52.67{\tiny$\pm$\,3.66}   & 31.79{\tiny$\pm$\,9.93}   & 63.94{\tiny$\pm$\,0.83}
& 72.51{\tiny$\pm$\,1.02}   & 37.01{\tiny$\pm$\,8.08}   & 54.98{\tiny$\pm$\,17.56}
& 1.22{\tiny$\pm$\,2.21}   & 3.31{\tiny$\pm$\,2.71}   & 3.49{\tiny$\pm$\,2.58} \\

& RPG
& 50.29{\tiny$\pm$\,2.26}   & 19.83{\tiny$\pm$\,1.91}   & \textbf{65.49{\tiny$\pm$\,0.14}}
& 69.85{\tiny$\pm$\,2.09}   & 37.37{\tiny$\pm$\,3.21}   & \textbf{77.60{\tiny$\pm$\,0.82}}
& \textbf{42.35{\tiny$\pm$\,2.81}}   & \textbf{39.20{\tiny$\pm$\,2.02}}   & \textbf{10.81{\tiny$\pm$\,1.06}} \\

& D2NWG
& 25.24{\tiny$\pm$\,11.69}   & 9.96{\tiny$\pm$\,0.00}   & 62.49{\tiny$\pm$\,0.01}
& 62.06{\tiny$\pm$\,15.47}   & 40.29{\tiny$\pm$\,0.05}   & 58.52{\tiny$\pm$\,16.12}
& 5.41{\tiny$\pm$\,0.00}   & 5.41{\tiny$\pm$\,0.00}   & 5.41{\tiny$\pm$\,0.00} \\

& TINA
& \textbf{55.01{\tiny$\pm$\,0.27}}   & 19.20{\tiny$\pm$\,0.34}   & 62.58{\tiny$\pm$\,0.03}
& \underline{73.12{\tiny$\pm$\,0.07}}   & 39.80{\tiny$\pm$\,0.04}   & 73.52{\tiny$\pm$\,0.15}
& 0.07{\tiny$\pm$\,0.01}   & 0.06{\tiny$\pm$\,0.01}   & 0.11{\tiny$\pm$\,0.02} \\
\midrule

\multirow{2}{*}{\rotatebox[origin=c]{90}{\textbf{\textsc{T2}}}}
& SANE
& 39.18{\tiny$\pm$\,9.19}   & 19.92{\tiny$\pm$\,0.75}   & 59.07{\tiny$\pm$\,1.18}
& 64.63{\tiny$\pm$\,1.53}   & 41.27{\tiny$\pm$\,3.12}   & 61.94{\tiny$\pm$\,6.31}
& \underline{7.90{\tiny$\pm$\,0.00}}   & \underline{7.90{\tiny$\pm$\,0.00}}   & \underline{7.90{\tiny$\pm$\,0.00}} \\

& HyperTrans.
& 54.31{\tiny$\pm$\,0.26}   & \textbf{n.s.}   & \textbf{n.s.}
& 69.86{\tiny$\pm$\,0.05}   & \textbf{n.s.}   & \textbf{n.s.}
& \textbf{n.s.}   & \textbf{n.s.}   & \textbf{n.s.} \\
\midrule

\multirow{3}{*}{\rotatebox[origin=c]{90}{\textbf{\textsc{T3}}}}
& NeuroGen
& \underline{54.46{\tiny$\pm$\,1.04}}   
& 19.25{\tiny$\pm$\,0.02}   
& \underline{65.07{\tiny$\pm$\,0.08}}

& 63.95{\tiny$\pm$\,1.36}   
& 39.59{\tiny$\pm$\,0.02}   
& \underline{76.65{\tiny$\pm$\,0.62}}

& 5.41{\tiny$\pm$\,0.00}   
& 3.41{\tiny$\pm$\,0.01}   
& 3.12{\tiny$\pm$\,0.04} \\

& WSP (GPT-6 Astra)
& 39.67{\tiny$\pm$\,0.75}
& \underline{43.00{\tiny$\pm$\,1.39}}
& 49.15{\tiny$\pm$\,1.40}

& 63.24{\tiny$\pm$\,1.86}
& \textbf{70.28{\tiny$\pm$\,2.18}}
& 65.11{\tiny$\pm$\,1.46}

& 6.18{\tiny$\pm$\,0.47}
& 5.98{\tiny$\pm$\,0.16}
& 5.89{\tiny$\pm$\,0.10} \\

& \cellcolor{blue!12} \method
& \cellcolor{blue!12}53.51{\tiny$\pm$\,2.17}   
& \cellcolor{blue!12}\textbf{55.39{\tiny$\pm$\,7.41}}   
& \cellcolor{blue!12}62.60{\tiny$\pm$\,1.58}

& \cellcolor{blue!12}\textbf{73.48{\tiny$\pm$\,0.94}}   
& \cellcolor{blue!12}\underline{53.47{\tiny$\pm$\,4.59}}   
& \cellcolor{blue!12}75.68{\tiny$\pm$\,0.52}

& \cellcolor{blue!12}4.21{\tiny$\pm$\,1.26}   
& \cellcolor{blue!12}4.13{\tiny$\pm$\,0.87}   
& \cellcolor{blue!12}3.90{\tiny$\pm$\,1.52} \\

\bottomrule
\end{tabular}
\end{adjustbox}
\end{table*}

\subsection{Evaluation on Image Segmentation Task}\label{sec:img_segmentation}

Table~\ref{tab:paramgen_seg} reports segmentation performance on Oxford-IIIT Pet, ISIC2018, and VOC2012. On the small targets, most methods recover weights close to the trained models, and the variance is much higher than in classification, with standard deviations of 17.56\% mIoU for P-Diff on ISIC2018 SegNet and 11.69\% for D2NWG on Oxford-Pet UNet. 
On VOC2012, every method except RPG collapses on SegFormer and FCN, and all methods fail on DeepLabV3. RPG retains 62.32\% of the trained performance on SegFormer, against 87.34\% on TinyImageNet ConvNeXt-Tiny at a similar parameter count.
We hypothesize that this difference comes from the task. A segmentation network produces a label for every pixel, and a small error in the weights changes the prediction of many pixels at once. A classifier produces one label per image, and the same error rarely changes the predicted label.
\emph{These results suggest that segmentation is more sensitive to small errors in generated parameters than classification, leading to much larger downstream performance degradation.}

\begin{table*}[h!]
\centering
\caption{Parameter generation on LoRA adaptation and reinforcement learning. Math (GSM8K) and coding (HumanEval) report Pass@1 (\%, $\uparrow$). Multimodal understanding (ScienceQA, MMMU) reports accuracy (\%, $\uparrow$). RL reports mean episodic return ($\uparrow$). \ding{55}: structurally incompatible. \textbf{Bold} and \underline{underline} mark the best and second-best among generation methods. \emph{LoRA generation remains effective across reasoning and multimodal tasks, while reinforcement learning is substantially more sensitive to parameter generation errors.}}
\label{tab:paramgen_mllm_rl}
\setlength{\tabcolsep}{4pt}
\renewcommand{\arraystretch}{1.15}
\begin{adjustbox}{max width=\textwidth}
\begin{tabular}{c l cc cc c c cc cc}
\toprule
& \multirow{3}{*}{\textbf{Method}}
& \multicolumn{6}{c}{\textbf{LoRA Adaptation}}
& \multicolumn{4}{c}{\textbf{Reinforcement Learning}} \\
\cmidrule(lr){3-8}\cmidrule(lr){9-12}
& & \multicolumn{2}{c}{GSM8K}
& \multicolumn{2}{c}{HumanEval}
& ScienceQA
& MMMU
& \multicolumn{2}{c}{LunarLander-v3}
& \multicolumn{2}{c}{Acrobot-v1} \\
\cmidrule(lr){3-4}\cmidrule(lr){5-6}\cmidrule(lr){7-7}\cmidrule(lr){8-8}\cmidrule(lr){9-10}\cmidrule(lr){11-12}
& & Llama & Qwen3 & Llama & Qwen3 & Qwen3VL & Qwen3VL & PPO & DQN & PPO & DQN \\
\midrule
\rowcolor{gray!10}
& Params (M)
& 24.31 & 17.43 & 24.31 & 17.43 & 6.423 & 6.423 & 0.010 & 0.005 & 0.010 & 0.005 \\
\rowcolor{gray!10}
& Trained Model
& 59.07 & 77.98 & 32.32 & 51.22 & 92.23 & 41.78 & 222.3 & 237.4 & -79.50 & -78.90 \\
\midrule

\multirow{5}{*}{\rotatebox[origin=c]{90}{\textbf{\textsc{T1}}}}
& P-Diff
& 12.28{\tiny$\pm$\,0.47}   & 73.39{\tiny$\pm$\,0.23}
& 28.78{\tiny$\pm$\,0.80}   & 29.51{\tiny$\pm$\,1.47}
& 67.42{\tiny$\pm$\,0.50}   & 36.64{\tiny$\pm$\,0.90}
& 224.11{\tiny$\pm$\,1.04}   & -316.67{\tiny$\pm$\,48.77}
& -83.26{\tiny$\pm$\,3.99}   & -500.00{\tiny$\pm$\,0.00} \\

& RPG
& 54.17{\tiny$\pm$\,1.53}   & \underline{78.04{\tiny$\pm$\,0.62}}
& 29.39{\tiny$\pm$\,0.80}   & 49.51{\tiny$\pm$\,1.32}
& 89.60{\tiny$\pm$\,0.29}   & \underline{40.71{\tiny$\pm$\,0.29}}
& 222.62{\tiny$\pm$\,16.55}   & -10.26{\tiny$\pm$\,139.11}
& \underline{-83.23{\tiny$\pm$\,4.85}}   & -459.72{\tiny$\pm$\,127.38} \\

& D2NWG
& 31.92{\tiny$\pm$\,20.92}   & 51.86{\tiny$\pm$\,22.97}
& 29.15{\tiny$\pm$\,0.51}   & 16.71{\tiny$\pm$\,12.35}
& 83.21{\tiny$\pm$\,3.52}   & 38.22{\tiny$\pm$\,1.94}
& \underline{249.69{\tiny$\pm$\,9.28}}   
& -23.39{\tiny$\pm$\,45.42}
& -97.88{\tiny$\pm$\,17.38}   
& -197.05{\tiny$\pm$\,41.88} \\

& TINA
& 37.45{\tiny$\pm$\,0.49}   & 76.20{\tiny$\pm$\,0.40}
& 31.34{\tiny$\pm$\,0.33}   & 47.80{\tiny$\pm$\,2.14}
& \textbf{91.65{\tiny$\pm$\,0.27}}   & 38.58{\tiny$\pm$\,0.55}
& -293.33{\tiny$\pm$\,183.86}   & -477.93{\tiny$\pm$\,243.15}
& -215.09{\tiny$\pm$\,149.10}   & -500.00{\tiny$\pm$\,0.00} \\

& LoRAGen
& \underline{56.98{\tiny$\pm$\,1.73}}
& \textbf{78.27{\tiny$\pm$\,0.82}}
& \underline{31.45{\tiny$\pm$\,0.68}}
& 50.36{\tiny$\pm$\,1.97}
& \underline{91.58{\tiny$\pm$\,2.43}}
& 40.27{\tiny$\pm$\,0.96}
& \ding{55} & \ding{55} & \ding{55} & \ding{55} \\
\midrule

\multirow{3}{*}{\rotatebox[origin=c]{90}{\textbf{\textsc{T2}}}}
& SANE
& 51.39{\tiny$\pm$\,0.42}   & 76.84{\tiny$\pm$\,0.65}
& 30.86{\tiny$\pm$\,0.93}   & 49.76{\tiny$\pm$\,1.27}
& 85.88{\tiny$\pm$\,1.07}   & 39.07{\tiny$\pm$\,0.61}
& 223.61{\tiny$\pm$\,8.22}   & -225.48{\tiny$\pm$\,181.82}
& -86.41{\tiny$\pm$\,3.94}   & -372.08{\tiny$\pm$\,161.38} \\

& DnD
& 52.63{\tiny$\pm$\,0.48}   & 76.33{\tiny$\pm$\,0.55}
& 30.42{\tiny$\pm$\,0.82}   & 49.71{\tiny$\pm$\,1.14}
& 89.10{\tiny$\pm$\,0.40}   & 40.38{\tiny$\pm$\,0.87}
& \ding{55} & \ding{55} & \ding{55} & \ding{55} \\

& T2L
& \textbf{57.83{\tiny$\pm$\,0.44}}   & 77.33{\tiny$\pm$\,0.40}
& 18.78{\tiny$\pm$\,1.25}   & 43.78{\tiny$\pm$\,4.08}
& 90.20{\tiny$\pm$\,0.26}   & \textbf{42.13{\tiny$\pm$\,0.58}}
& \ding{55} & \ding{55} & \ding{55} & \ding{55} \\
\midrule

\multirow{3}{*}{\rotatebox[origin=c]{90}{\textbf{\textsc{T3}}}}
& NeuroGen
& 43.25{\tiny$\pm$\,0.41}   & 77.31{\tiny$\pm$\,0.54}
& \textbf{35.13{\tiny$\pm$\,0.93}}   & \textbf{62.93{\tiny$\pm$\,1.00}}
& 86.68{\tiny$\pm$\,0.14}   & 38.84{\tiny$\pm$\,0.59}
& 221.13{\tiny$\pm$\,15.18}   
& \underline{128.67{\tiny$\pm$\,30.26}}
& \textbf{-82.24{\tiny$\pm$\,3.66}}   
& \underline{-119.95{\tiny$\pm$\,42.33}} \\

& WSP (GPT-6 Astra)
& 15.03{\tiny$\pm$\,2.24}
& 75.34{\tiny$\pm$\,1.91}
& 29.88{\tiny$\pm$\,0.00}
& \underline{52.44{\tiny$\pm$\,13.83}}
& 85.84{\tiny$\pm$\,1.43}
& 36.81{\tiny$\pm$\,5.22}
& \textbf{270.48{\tiny$\pm$\,5.47}}
& \textbf{272.61{\tiny$\pm$\,3.87}}
& -86.97{\tiny$\pm$\,6.98}
& \textbf{-86.06{\tiny$\pm$\,4.25}} \\

& \cellcolor{blue!12} \method
& \cellcolor{blue!12}32.47{\tiny$\pm$\,0.36}   & \cellcolor{blue!12}76.56{\tiny$\pm$\,0.47}
& \cellcolor{blue!12}30.16{\tiny$\pm$\,0.87}   & \cellcolor{blue!12}47.66{\tiny$\pm$\,1.40}
& \cellcolor{blue!12}84.26{\tiny$\pm$\,0.37}   & \cellcolor{blue!12}39.36{\tiny$\pm$\,0.63}
& \cellcolor{blue!12}216.75{\tiny$\pm$\,12.36}   & \cellcolor{blue!12}-109.10{\tiny$\pm$\,42.74}
& \cellcolor{blue!12}-84.82{\tiny$\pm$\,3.10}   & \cellcolor{blue!12}-423.90{\tiny$\pm$\,93.07} \\

\bottomrule
\end{tabular}
\end{adjustbox}
\end{table*}


\subsection{Evaluation on LoRA Adaptation Tasks}\label{sec:multi}

Table~\ref{tab:paramgen_mllm_rl} reports LoRA generation on reasoning, coding, and multimodal tasks. At comparable parameter scales, LoRA adapters are substantially easier to generate than full model parameters, with some methods approaching trained-adapter performance.
Methods built for LoRA generation lead on reasoning and multimodal tasks, with T2L at 57.83\% on GSM8K with Llama against 59.07\% trained and LoRAGen at 78.27\% on GSM8K with Qwen3 against 77.98\% trained. Their advantage comes from the training loss. T2L trains the hypernetwork with the downstream task loss, and LoRAGen supervises the full adaptation matrix $\Delta W = BA$ with direction and spectral losses, which avoids the non-uniqueness of the low-rank factors.
\emph{For training objectives, reconstructing the full adaptation matrix is more effective than reconstructing the LoRA matrices $A$ and $B$ separately, while downstream task loss provides an effective alternative.}

\subsection{Evaluation on Reinforcement Learning Task}\label{sec:RL}

Table~\ref{tab:paramgen_mllm_rl} reports parameter generation performance on reinforcement learning tasks. Generated PPO policies remain close to the trained baselines across both environments, whereas DQN shows much larger performance gaps and all methods except WSP fail to match the trained policies. On LunarLander-v3, NeuroGen reaches 128.67 and RPG drops to -10.26, while WSP reaches 272.61, compared with 237.4 for the trained model. WSP also reaches -86.06 on Acrobot-v1 against -78.90 for the trained model. In DQN, the agent takes the action with the highest Q-value, and a small error in the parameters changes which action ranks first and leads to a different policy.
%
%
\emph{Learning to generate reinforcement learning policies is highly sensitive to small parameter errors, which can alter action values or rankings and lead to substantially different action selections and returns.}

%
\subsection{Efficiency Study}
\begin{wrapfigure}{r}{0.6\textwidth}
  \centering
  \vspace{-4mm}
  \includegraphics[width=0.6\textwidth]{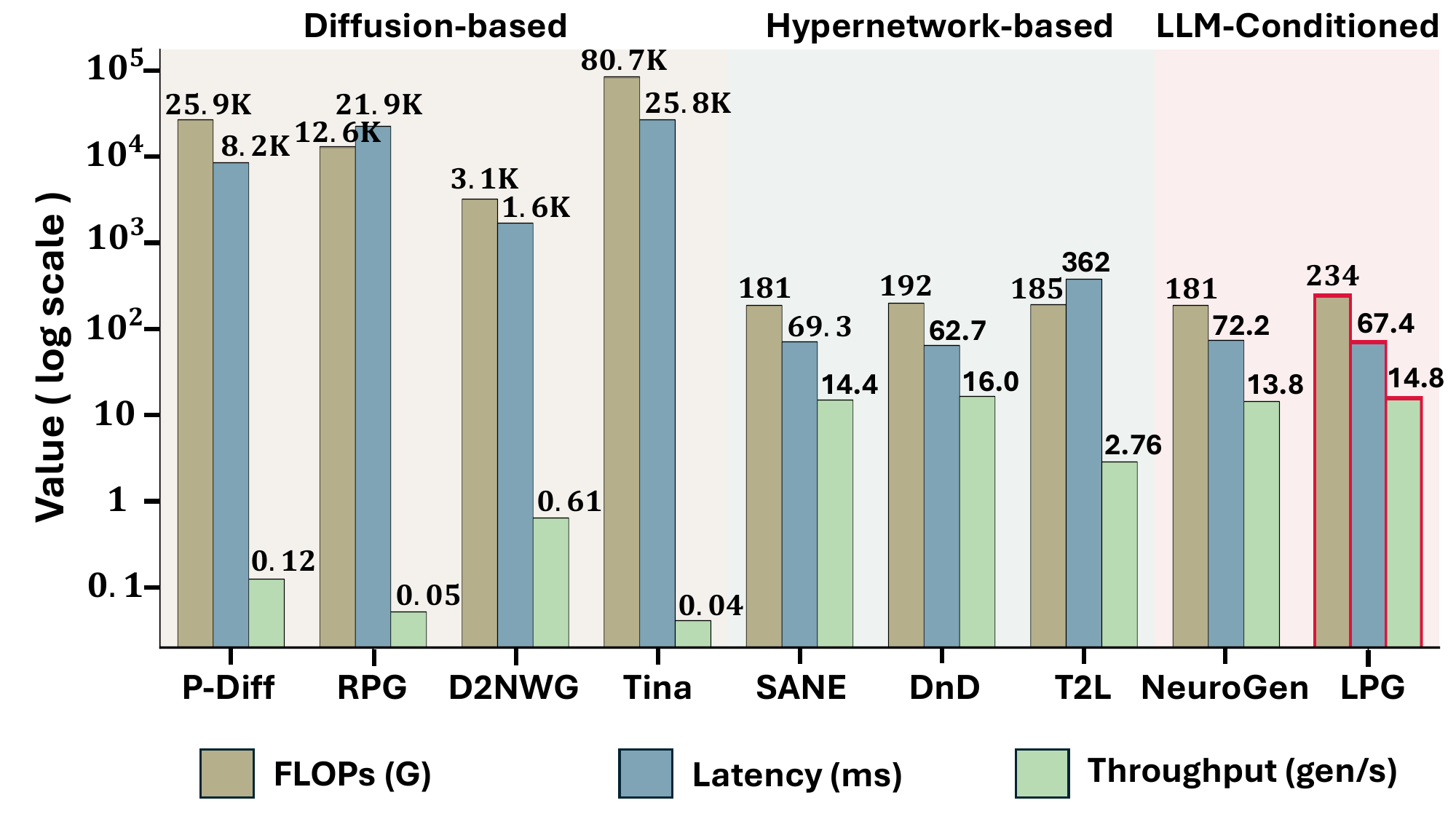}
  \caption{Efficiency comparison on Qwen3-1.7B LoRA adaptation. FLOPs (G): compute per adapter; latency (ms): wall-clock time; throughput (gen/s): adapters generated per second.}
  \label{fig:efficiency}
  \vspace{-4mm}
\end{wrapfigure}

%
We compare end-to-end generation efficiency on Qwen3-1.7B LoRA adaptation in Figure~\ref{fig:efficiency}. 
Diffusion-based methods remain competitive in accuracy across Table~\ref{tab:paramgen_mllm_rl} but cost far more compute per generation. P-Diff flattens the entire weight and requires to reconstruct the full weight at once, which leads to 25.9K GFLOPs per generation and a throughput of only 0.12 gen/s. RPG generates weights token by token through its recurrent Mamba backbone, and each token further requires multi-step denoising. This sequential nature prevents parallelization and becomes increasingly expensive as the target parameter count grows, resulting in 21.9K GFLOPs and 0.05 gen/s. TINA combines attention-based processing with multi-step denoising across the full weight tensor, reaching the highest compute at 80.7K GFLOPs and the lowest throughput at 0.04 gen/s. In contrast, hypernetwork-based and LLM-conditioned methods avoid iterative denoising entirely. SANE, DnD, NeuroGen, and \method use lightweight decoders such as convolutional or MLP hypernetworks that produce weights in a single forward pass.

\subsection{Cross-Task Generalization Study}
\label{sec:crosstask}

We evaluate RPG, D2NWG, TINA, NeuroGen, and \method on CIFAR-10 Binary Pairs, Mini-ImageNet 10-way, and CIFAR-10 Binary Subset in Table~\ref{tab:generalization} with settings detailed in Appendix~\ref{app:crosstask}. 
On CIFAR-10 Binary Pairs and Mini-ImageNet 10-way, the target is the full parameters of a 4-layer CNN with about 153K parameters, and each class appears in a small fraction of the training tasks. On CIFAR-10 Binary Subset, the target is the classification head of ViT-Tiny with around 37k parameters, and each class appears in roughly half of the training tasks.
RPG, TINA, and \method perform well on both seen and unseen tasks on CIFAR-10 Binary Subset, reaching 95.79\%, 94.27\%, and 97.51\% on seen tasks and 95.24\%, 92.46\%, and 96.90\% on unseen tasks.
In contrast, on both seen and unseen tasks, most methods perform close to the chance level of 50\% on CIFAR-10 Binary Pairs and 10\% on Mini-ImageNet 10-way, while TINA reaches 35.62\% on seen tasks and 20.35\% on unseen tasks on Mini-ImageNet 10-way.
\textit{These results suggest that parameter generation methods generalize across tasks only when the generation target has fewer parameters and the conditioning is dense.}

\begin{table*}[h!]
\centering
\caption{Cross-task generalization on CIFAR-10 Binary Pairs, Mini-ImageNet 10-way, and CIFAR-10 Binary Subset. 
We report top-1 accuracy (\%)$\uparrow$ averaged over $K=10$ sampled weights and 3 random seeds. Seen and Unseen denote the average over seen tasks and held-out tasks respectively. 
Comb-1/2/3 denote randomly selected unseen 10-way combinations of Mini-ImageNet. 
\textbf{Bold} indicates the best result, and \underline{underline} indicates the second best.
\textit{Cross-task generalization appears when the generation target has fewer parameters and the conditioning is dense.}
}
\label{tab:generalization}
\small
\setlength{\tabcolsep}{3.6pt}
\renewcommand{\arraystretch}{1.12}
\begin{adjustbox}{max width=\textwidth}
\begin{tabular}{lccccc@{\hspace{0.9em}}ccccc@{\hspace{0.8em}}cc}
\toprule
\multirow{3}{*}{Method}
& \multicolumn{5}{c}{CIFAR-10 Binary Pairs}
& \multicolumn{5}{c}{Mini-ImageNet 10-way}
& \multicolumn{2}{c}{\makecell{\scriptsize  CIFAR-10 \\[-1pt]\scriptsize Binary Subset}} \\
\cmidrule(lr){2-6}
\cmidrule(lr){7-11}
\cmidrule(lr){12-13}
& Seen
& \multicolumn{4}{c}{Unseen}
& Seen
& \multicolumn{4}{c}{Unseen}
& Seen
& Unseen \\
\cmidrule(lr){2-2}
\cmidrule(lr){3-6}
\cmidrule(lr){7-7}
\cmidrule(lr){8-11}
\cmidrule(lr){12-12}
\cmidrule(lr){13-13}
& Avg
& bird/deer
& bird/horse
& dog/horse
& Avg
& Avg
& Comb-1
& Comb-2
& Comb-3
& Avg
& Avg
& Avg \\
\midrule
RPG
& 51.45{\tiny $\pm$ 1.11}
& \underline{50.81}{\tiny $\pm$ 2.59}
& \underline{50.37}{\tiny $\pm$ 2.83}
& 50.08{\tiny $\pm$ 1.91}
& \underline{50.42}{\tiny $\pm$ 2.49}
& 9.99{\tiny $\pm$ 1.15}
& 10.06{\tiny $\pm$ 1.03}
& 10.10{\tiny $\pm$ 1.07}
& 9.47{\tiny $\pm$ 1.11}
& \underline{10.05}{\tiny $\pm$ 1.38}
& \underline{95.79}{\tiny $\pm$ 1.28}
& \underline{95.24}{\tiny $\pm$ 1.28} \\
D2NWG
& \textbf{59.38}{\tiny $\pm$ 7.91}
& \textbf{52.06}{\tiny $\pm$ 4.13}
& \textbf{54.33}{\tiny $\pm$ 11.7}
& \underline{50.51}{\tiny $\pm$ 9.55}
& \textbf{52.30}{\tiny $\pm$ 1.92}
& \underline{11.00}{\tiny $\pm$ 1.30}
& 8.24{\tiny $\pm$ 2.51}
& \underline{10.36}{\tiny $\pm$ 2.24}
& \underline{10.78}{\tiny $\pm$ 3.26}
& 9.80{\tiny $\pm$ 1.11}
& 48.49{\tiny $\pm$ 4.76}
& 50.40{\tiny $\pm$ 11.65}\\
TINA
& 50.32{\tiny $\pm$ 1.76}
& 50.11{\tiny $\pm$ 3.39}
& 48.04{\tiny $\pm$ 1.03}
& \textbf{50.96}{\tiny $\pm$ 3.36}
& 49.70{\tiny $\pm$ 1.22}
& \textbf{35.62}{\tiny $\pm$ 3.35}
& \textbf{15.67}{\tiny $\pm$ 3.49}
& \textbf{19.96}{\tiny $\pm$ 3.45}
& \textbf{16.48}{\tiny $\pm$ 2.74}
& \textbf{20.35}{\tiny $\pm$ 4.48}
& 94.27{\tiny $\pm$ 1.77}
& 92.46{\tiny $\pm$ 2.71} \\
NeuroGen
& 50.00{\tiny $\pm$ 0.00}
& 50.00{\tiny $\pm$ 0.00}
& 50.00{\tiny $\pm$ 0.00}
& 50.00{\tiny $\pm$ 0.00}
& 50.00{\tiny $\pm$ 0.00}
& 10.00{\tiny $\pm$ 0.00}
& 10.00{\tiny $\pm$ 0.00}
& 10.00{\tiny $\pm$ 0.00}
& 10.00{\tiny $\pm$ 0.00}
& 10.00{\tiny $\pm$ 0.00}
& 50.07{\tiny $\pm$ 15.23}
& 49.95{\tiny $\pm$ 14.64} \\
\midrule
\rowcolor{blue!10}
\textbf{\method}
& \underline{54.62}{\tiny $\pm$ 7.78}
& 50.08{\tiny $\pm$ 0.11}
& 49.92{\tiny $\pm$ 0.09}
& 50.05{\tiny $\pm$ 0.13}
& 50.02{\tiny $\pm$ 0.10}
& 9.81{\tiny $\pm$ 1.85}
& \underline{10.08}{\tiny $\pm$ 0.04}
& 10.13{\tiny $\pm$ 0.05}
& 9.32{\tiny $\pm$ 0.12}
& 9.98{\tiny $\pm$ 0.88}
& \textbf{97.51}{\tiny $\pm$ 1.12}
& \textbf{96.90}{\tiny $\pm$ 1.12} \\
\bottomrule
\end{tabular}
\end{adjustbox}
\end{table*}

\subsection{Ablation Study}

\begin{wrapfigure}{r}{0.55\textwidth}
  \centering
  \includegraphics[width=0.57\textwidth]{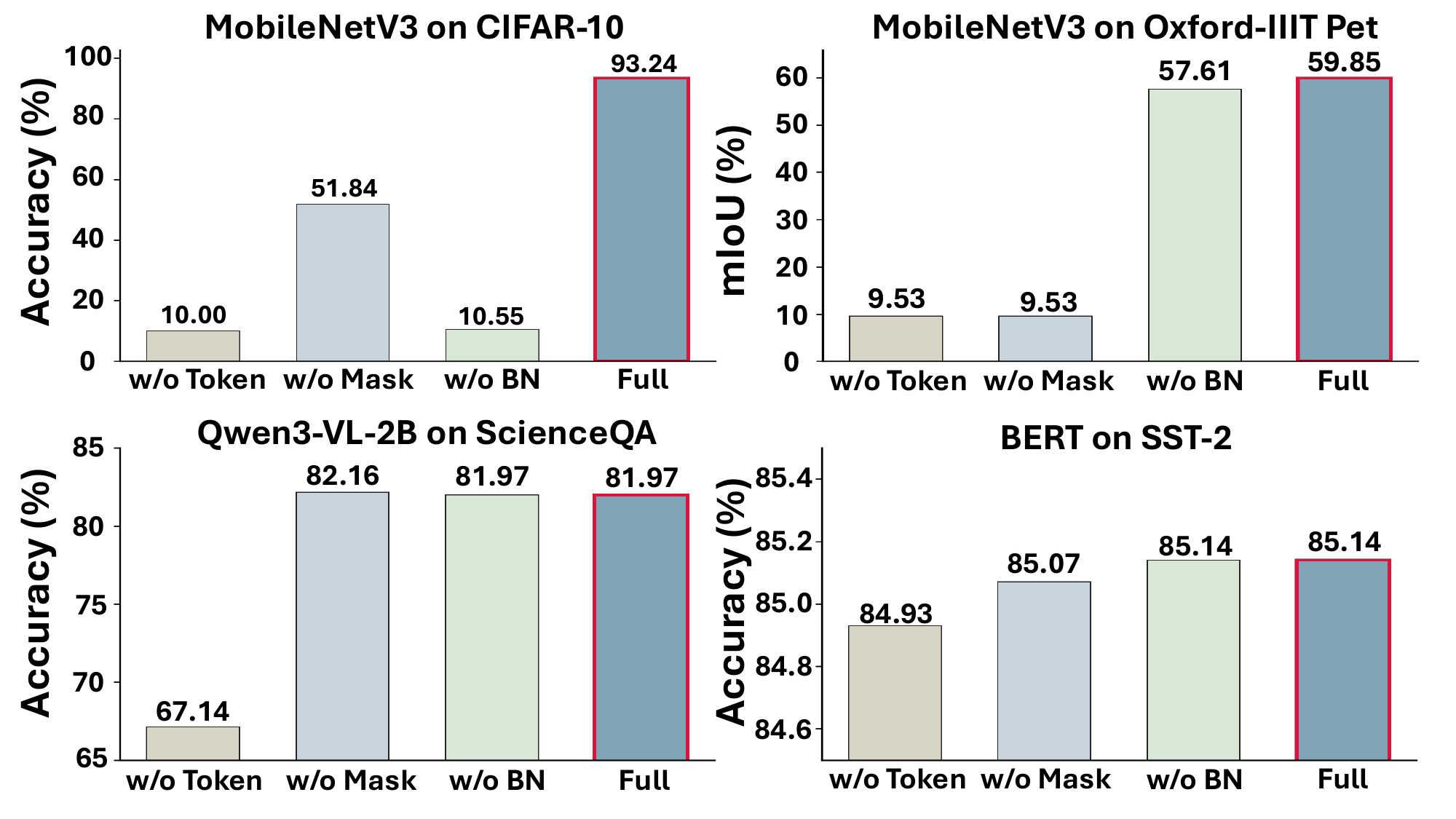}
  \vspace{-9mm}
  \caption{Ablation study of our proposed \method.}
  \label{fig:ablation}
  \vspace{-3mm}
\end{wrapfigure}

We ablate three components of \method across four tasks in Figure~\ref{fig:ablation}: per-layer tokenization versus flat-vector chunking, the validity mask that excludes padding from reconstruction loss, and the log-pivot transform for BatchNorm running variance. Removing per-layer tokenization causes the largest drops, with MobileNetV3 on CIFAR-10 falling from 93.24\% to 10.00\% and Oxford-IIIT Pet from 59.85\% to 9.53\%, confirming that preserving layer structure is critical for architectures with heterogeneous layers.
The BN transform is equally important on these settings but has no effect on SST-2 and ScienceQA, whose target architectures contain no BatchNorm. The validity mask has its largest impact on full weight generation, where CIFAR-10 MobileNetV3 drops from 93.24\% to 51.84\% without it, but has negligible effect on LoRA adaptation where padding is minimal. More ablation study experiment results can be found in Appendix~\ref{app:add_ab_study}. \emph{Each component plays an effective role across target models, and all three are necessary for \method on the parameter generation tasks.}

\section{Findings, Limitations, and Future Directions}
\label{sec:discussion}
%

\noindent\textbf{Findings.} We identify three main findings across the benchmark from three perspectives:
\begin{itemize}[leftmargin=8pt, itemsep=1pt, topsep=1pt]
\item \emph{Task perspective}: Compared with image classification, text classification, and LoRA adaptation, the evaluated methods produce less reliable parameters for image segmentation and reinforcement learning, where small errors in generated parameters can substantially affect pixel-level predictions or action selection.
\item \emph{Training perspective}: Better training objectives improve LoRA generation: reconstructing the full adaptation matrix is more effective than reconstructing the matrices \(A\) and \(B\) separately, while direct optimization of the downstream task loss provides another effective training objective (\S~\ref{sec:multi}).
\item \emph{Target model size perspective}: Performance gaps increase as target models grow larger, and architectures with mixed layer types show even larger gaps, with several examined methods reaching near-random performance (\S~\ref{sec:classification}).
\end{itemize}

\noindent\textbf{Limitations.}
(1) Although \ours covers commonly representative task domains, it does not include several specialized domains such as finance, law, and healthcare, which limits the breadth of our conclusions.
(2) \method is simple to implement and is not tied to a specific task or dataset. In principle, the framework remains applicable to larger models. However, full-parameter generation for billion-scale models incurs substantial computational and memory costs due to the sheer size of the target models. Given these resource requirements, we have not evaluated billion-scale models in this work at this moment.
(3) Our prompt set already includes diverse controlled variations, but robustness to noisy, ambiguous, or adversarial instructions remains underexplored.

\noindent\textbf{Future Directions.} 
Based on the findings and limitations, we suggest to explore following directions: 
(1) Future exploration should include more domain-specific tasks, e.g. finance, law, and healthcare. Zooming into domain-specific tasks would further reveal how well parameter generation generalizes to specialized knowledge and domain-specific requirements.
(2) Future exploration should develop more effective and efficient training strategies for parameter generation. Advancing the training process would further improve the consistency of downstream performance and reduce computational cost.
(3) Future exploration should strengthen the robustness of conditional parameter generation against adversarial and poisoning attacks. Improving robustness would further enhance the reliability of generated parameters under corrupted or malicious conditions.

\section{Conclusion}
\label{sec:conclusion}

In this paper, we introduce \ours, the first comprehensive benchmark for neural network parameter generation, comprising 44,000 trained checkpoints across 41 architectures, 29 datasets, and seven task domains. Through a unified evaluation of eleven representative methods, we identify consistent performance gaps on large target models and architectures with diverse layer types, strong sensitivity to parameter errors in image segmentation and reinforcement learning, and distinct effects of supervision objectives in LoRA generation. We further propose \method, a simple yet effective two-stage baseline combining structure-aware weight tokenization with prompt-conditioned latent generation, which achieves performance comparable to existing generation methods and serves as a reference baseline for future work on \ours. Finally, we summarize the main observations, limitations of this field, and discuss promising directions for future research.

\subsection*{AI use statement}

We used Anthropic Claude as an assistive tool during the writing process to support manuscript drafting and editing, including improving grammar, wording, and LaTeX formatting. All AI-assisted text was reviewed by the authors, who made the final scientific and methodological decisions and take full responsibility for the correctness and content of the paper.

\subsection*{Reproducibility statement}

To support reproducibility, we provide detailed descriptions of the benchmark construction, data processing pipeline, evaluation protocols, and experimental settings in the appendix. Our implementation, including preprocessing, training, and evaluation scripts, is available at \url{https://github.com/ResurrectionV/ParaGen-Bench}. Due to the size of the benchmark, the complete dataset is hosted in a public repository at \url{https://huggingface.co/datasets/AnonymousAuthorEE33/ParaGen-Bench}. All reported experiments can be reproduced using the released code, configurations, and data resources.

\bibliography{iclr2027_conference}
\bibliographystyle{iclr2027_conference}

\appendix
\newpage

\appendix


\section{Implementation Details}
\label{app:implementation-details}

We conduct all experiments on four NVIDIA H100 NVL GPUs with 96~GB memory each, using PyTorch~2.10.0 and Python~3.12.13.

\subsection{Baselines Evaluated}

We use official implementations when available, adapt D2NWG into an end-to-end pipeline, and reimplement TINA and HyperTransformer following their papers.

\subsubsection{Diffusion-based Methods}
\label{app:baseline_diffusion}

\paragraph{P-Diff~\citep{pdiff}.} 
P-Diff is an unconditional generator. It flattens a selected subset of trained parameters into 1D vectors and trains an autoencoder to reconstruct them, then trains a standard latent diffusion model~\citep{ddpm,sd} to synthesize these latent representations from random noise. At inference it takes Gaussian noise as input and outputs the parameter subset through the frozen decoder, which is loaded back into the target network.

\paragraph{RPG~\citep{rpg}.} 
RPG is an unconditional generator that scales to full network parameters. It partitions the parameters into non-overlapping tokens with layer-wise normalization, permutation states, and position embeddings, and a recurrent model produces per-token prototypes that capture inter-token relationships. These prototypes serve as conditions for a 1D diffusion process, which takes random noise as input and outputs the complete parameter set.

\paragraph{D2NWG~\citep{dnnwg}.} 
D2NWG is a dataset-conditioned generator. A VAE~\citep{vae} encodes model weights into latents, while a Set Transformer encodes the target dataset into a dataset embedding from per-sample features. A latent diffusion model is then trained on the weight latents conditioned on this embedding, taking data samples from the target task as input and outputting weights through the VAE decoder.

\paragraph{TINA~\citep{tina}.} 
TINA is a prompt-conditioned generator. A CLIP text encoder embeds the natural-language task description, and a diffusion transformer (DiT) conditioned on this embedding denoises random noise into model parameters. It takes the task prompt as input and outputs the parameters of the target network, with a classification sequence padding strategy that allows varying numbers of output classes.

\paragraph{LoRAGen~\citep{loragen}.} 
LoRAGen is a prompt-conditioned latent diffusion method for LoRA generation. It first trains a LoRA autoencoder to encode adapters into a latent space, with supervision applied to the full adaptation matrix $\Delta W = BA$ to avoid the non-uniqueness of the low-rank factors $A$ and $B$. A module-aware Mixture-of-Experts decoder models the heterogeneous weight distributions across different network modules. In the second stage, a diffusion transformer conditioned on a natural-language task description generates the latent representation from noise, which is decoded into task-specific LoRA parameters.

\subsubsection{Hypernetwork-based Methods}
\label{app:baseline_hypernet}

\paragraph{SANE~\citep{sane}.} 
SANE is an unconditional generator built on a sequential autoencoder for neural embeddings. It reshapes model weights into 2D matrices and slices them into fixed-size tokens, each augmented with a positional embedding encoding the sequence, layer, and within-layer index, and trains an encoder-decoder with a combination of masked reconstruction and contrastive losses. Unlike diffusion methods, generation does not start from noise: SANE samples token embeddings from the learned representation space via kernel density estimation over existing model embeddings, and decodes them sequentially into the target network.

\paragraph{HyperTransformer~\citep{hypertransformer}.} 
HyperTransformer is a data-conditioned generator originally designed for few-shot learning. A transformer weight generator takes a support set of labeled samples as input, where each token concatenates an image embedding, an activation embedding from the previous layer, and the sample label, and predicts the weights of the target CNN layer by layer in a single forward pass. The whole generator is trained end-to-end by backpropagating the query-set loss of the generated network.

\paragraph{T2L~\citep{t2l}.} 
T2L is a hypernetwork-based method for LoRA generation. A frozen text encoder embeds the task description, and the concatenation of this embedding with learnable module-type and layer-index embeddings is mapped through an MLP to the low-rank matrices $A$ and $B$ of every target layer in a single forward pass. It is trained either by reconstructing pre-trained adapters or by supervised fine-tuning on the downstream task.

\paragraph{DnD~\citep{dnd}.} 
DnD is a hypernetwork-based method that maps unlabeled task prompts directly to LoRA weights. A frozen text encoder distills a batch of prompts into condition embeddings, and a cascaded hyper-convolutional decoder expands them into the full set of LoRA matrices for every layer. It is trained on randomly paired prompt batches and LoRA checkpoints with a weighted MSE loss against the tokenized target weights.

\subsubsection{LLM-conditioned Methods}
\label{app:baseline_llm}

\paragraph{NeuroGen~\citep{neurogen}.}
NeuroGen is an LLM-conditioned method with a two-stage pipeline. Learnable
special tokens are fed into a LoRA-tuned LLM together with the instruction, and
an MLP projection maps the output hidden states to the target parameters. Stage
one aligns the generated weights with trained checkpoints, and stage two tunes
on task-specific instructions and data samples. It takes an instruction and data
samples as input and outputs the full parameter set in a single pass.

\paragraph{WSP~\citep{takehi2026weightspace}.}
WSP is a new paradigm and concept that uses an LLM to read and modify the weights of a neural network directly. WSP does not train a generator on the checkpoint pools. The LLM reasons about the failures of the target network and writes the target parameters, which are loaded into the target network.

\paragraph{\method (Ours).} 
\method is a prompt-conditioned method with a two-stage pipeline. Stage one trains TokenVAE, a weight autoencoder over per-layer tokens with structured positional encoding, masked reconstruction, and BatchNorm reparameterization. Stage two trains an MLP projector that maps prompt embeddings from a frozen LLM into the learned latent space. It takes a task prompt as input and outputs the target parameters through the TokenVAE decoder.

\subsection{Details of Selected Dataset and Architectures}
\label{app:benchdata_detail}

Table~\ref{tab:coverage} summarizes the target architectures, datasets, generation targets, and evaluation metrics across \ours. 
The benchmark covers seven task domains with 41 target architectures and 29 datasets, and every architecture--dataset combination within a domain forms one setting, giving 285 settings in total, where the 12 subsets of KodCode-V1 count as separate datasets.
The benchmark spans both full-parameter generation and LoRA generation. Image classification, text classification, image segmentation, and reinforcement learning use full model parameters as generation targets, while mathematical reasoning, code generation, and multimodal understanding use LoRA adapters applied to pretrained language and vision-language models. Architectures with the suffix \textit{mini} are lightweight variants implemented from scratch for this benchmark, while the remaining models are drawn from widely used model families and open-source implementations.

\subsubsection{Datasets}
\label{app:datasets}

\noindent\textbf{Image Classification.}
We include MNIST~\citep{mnist}, CIFAR-10~\citep{cifar10}, SVHN~\citep{svhn}, Fashion-MNIST~\citep{fashion}, and TinyImageNet~\citep{imagenet}.

\noindent\textbf{Text Classification.}
We include SST-2~\citep{sst2}, AG News~\citep{agnews}, IMDB~\citep{imdb}, TREC~\citep{li2002learning}, and GoEmotions~\citep{demszky2020goemotions}.

\noindent\textbf{Image Segmentation.}
We include Oxford-IIIT Pet~\citep{oxfordpet}, ISIC2018~\citep{isic2018}, CamVid~\citep{brostow2009semantic}, Pascal Context~\citep{Mottaghi_2014_CVPR}, and VOC2012~\citep{pascalvoc}.

\noindent\textbf{Mathematical Reasoning.}
We include GSM8K~\citep{cobbe2021training}, MATH~\citep{math}, AQuA-RAT~\citep{ling2017program}, and MathQA~\citep{amini2019mathqa}.

\noindent\textbf{Code Generation.}
We include MBPP~\citep{austin2021program}, APPS~\citep{apps}, KodCode-V1~\citep{xu2025kodcode}, and additionally evaluate generation methods on HumanEval~\citep{humaneval}.

\noindent\textbf{Multimodal Understanding.}
We include ScienceQA~\citep{lu2022learn}, A-OKVQA~\citep{schwenk2022okvqa}, ChartQA~\citep{masry2022chartqa}, and MMMU~\citep{mmmu}.

\noindent\textbf{Reinforcement Learning.}
We include CartPole-v1, Acrobot-v1, and LunarLander-v3 from Gymnasium~\citep{towers2026gymnasium}.

\subsubsection{Architectures}
\label{app:arcs}

\noindent\textbf{Image Classification.}
We include MLP-mini, CNN-mini, ResNet-mini, ViT-mini, ResNet-18~\citep{resnet}, MobileNetV3-Large~\citep{mobilenetv3}, ConvNeXt-Pico~\citep{convnext}, ViT-Small~\citep{vit}, ConvNeXt-Tiny~\citep{convnext}, and MobileNetV4-Hybrid-Large-075~\citep{qin2024mobilenetv4}.

\noindent\textbf{Text Classification.}
We include MLP-mini, RNN, LSTM, Transformer-mini, BERT-tiny~\citep{berttiny}, BERT-Base~\citep{bert}, DistilBERT~\citep{distilbert}, RoBERTa-Base~\citep{roberta}, GPT-2 Small~\citep{gpt2}, T5-Small~\citep{t5}, DeBERTa-v3-Small~\citep{deberta}, ELECTRA-Small~\citep{clark2020electra}, DeBERTa-v3-XSmall~\citep{deberta}, and DistilRoBERTa-Base.

\noindent\textbf{Image Segmentation.}
We include UNet-mini, SegNet-mini, ViT-mini, MobileNetV3-Small~\citep{mobilenetv3}, DeepLabV3-ResNet50~\citep{deeplabv3}, FCN-ResNet50~\citep{fcn}, and SegFormer-B2~\citep{xie2021segformer}.

\noindent\textbf{Mathematical Reasoning and Code Generation.}
We use Llama-3.2-1B~\citep{llama3}, Llama-3.2-3B~\citep{llama3}, Qwen3-1.7B-Base~\citep{qwen3}, Qwen3-4B-Base~\citep{qwen3}, Gemma-2-2B~\citep{gemma2}, and Gemma-3-1B~\citep{gemma3} as target models for LoRA generation.

\noindent\textbf{Multimodal Understanding.}
We use Qwen3-VL-2B-Instruct~\citep{qwen3vl}, Qwen3-VL-4B-Instruct~\citep{qwen3vl}, InternVL3-2B~\citep{zhu2025internvl3}, and Gemma-3-4B-IT~\citep{gemma3}.

\noindent\textbf{Reinforcement Learning.}
We use MLP-based PPO and DQN agents as full-parameter generation targets.

\begin{table}[h]
\centering
\footnotesize
\caption{
Coverage and statistics of \ours across seven task domains.
Architectures with the suffix \textit{mini} are lightweight variants implemented from scratch for this benchmark.
Full denotes full-weight generation and LoRA denotes low-rank adapter generation.
}
\label{tab:coverage}

\resizebox{\textwidth}{!}{%
\begin{tabular}{@{}l p{6.2cm} p{3.6cm} c l c c c@{}}
\toprule
\textbf{Domain}
& \textbf{Architectures}
& \textbf{Datasets}
& \textbf{Target}
& \textbf{Metric}
& \textbf{\# Settings}
& \textbf{\# Ckpts}
& \textbf{\# Prompts} \\
\midrule

Image classification
& MLP-mini, CNN-mini, ResNet-mini, ViT-mini, ResNet-18,
MobileNetV3-Large, ConvNeXt-Pico, ViT-Small, ConvNeXt-Tiny,
MobileNetV4-Hybrid-Large-075 (10)
& MNIST, CIFAR-10, SVHN, Fashion-MNIST, TinyImageNet (5)
& Full
& Accuracy
& 50
& 10,000
& 2,500 \\

\midrule
Text classification
& MLP-mini, RNN, LSTM, Transformer-mini, BERT-tiny, BERT-Base,
DistilBERT, RoBERTa-Base, GPT-2 Small, T5-Small,
DeBERTa-v3-Small, ELECTRA-Small, DeBERTa-v3-XSmall,
DistilRoBERTa-Base (14)
& SST-2, AG-NEWS, IMDB, TREC, GoEmotions (5)
& Full
& Accuracy, micro-F1, macro-F1
& 70
& 14,000
& 3,500 \\

\midrule
Image segmentation
& UNet-mini, SegNet-mini, ViT-mini, MobileNetV3-Small,
DeepLabV3-ResNet50, FCN-ResNet50, SegFormer-B2 (7)
& Oxford-IIIT Pet, ISIC2018, CamVid, Pascal Context, VOC2012 (5)
& Full
& mIoU, Dice
& 35
& 7,000
& 1,750 \\

\midrule
Mathematical reasoning
& Llama-3.2-1B, Llama-3.2-3B, Qwen3-1.7B-Base,
Qwen3-4B-Base, Gemma-2-2B, Gemma-3-1B (6)
& GSM8K, MATH, AQuA-RAT, MathQA (4)
& LoRA
& Pass@1, Accuracy
& 24
& 2,400
& 1,200 \\

\midrule
Code generation
& Llama-3.2-1B, Llama-3.2-3B, Qwen3-1.7B-Base,
Qwen3-4B-Base, Gemma-2-2B, Gemma-3-1B (6)
& MBPP, APPS, KodCode-V1 (12 subsets) (3)
& LoRA
& Pass@1
& 84
& 8,400
& 4,200 \\

\midrule
Multimodal understanding
& Qwen3-VL-2B-Instruct, Qwen3-VL-4B-Instruct,
InternVL3-2B, Gemma-3-4B-IT (4)
& ScienceQA, A-OKVQA, ChartQA, MMMU (4)
& LoRA
& Accuracy
& 16
& 1,600
& 800 \\

\midrule
Reinforcement learning
& MLP-based PPO and DQN agents (2)
& CartPole-v1, Acrobot-v1, LunarLander-v3 (3)
& Full
& Episodic return
& 6
& 600
& 300 \\

\midrule
\textbf{Total}
& \textbf{41 architectures}
& \textbf{29 datasets}
& --
& --
& \textbf{285}
& \textbf{44,000}
& \textbf{14,250} \\

\bottomrule
\end{tabular}%
}
\end{table}

\subsection{Benchmark Construction}
\label{app:benchmark_construction}

\paragraph{Full-parameter targets.}
For image classification, text classification, image segmentation, and reinforcement learning, the generation target is the full model state required for inference. 
We first train each target network using a task- and architecture-specific recipe to obtain a converged reference checkpoint. 
For classification and segmentation, we initialize a new AdamW optimizer from this checkpoint and continue training for 200 optimization steps using the same batch size as in the initial training stage and a cosine learning-rate schedule that decays to $1\times10^{-5}$.
We save the complete model state after every optimization step, yielding 200 checkpoints per architecture--dataset condition. For reinforcement learning, we continue training the converged agent for 100 policy updates with a reduced learning rate and save the agent after every update, yielding 100 checkpoints per condition.


\paragraph{LoRA targets.}
For mathematical reasoning, code generation, and multimodal understanding, we use LoRA adapters as the parameter-generation targets while keeping the pretrained backbone frozen. For a pretrained linear transformation $\mathbf{W}_0 \in \mathbb{R}^{d_{\mathrm{out}}\times d_{\mathrm{in}}}$, LoRA parameterizes the adapted weight as
\[
\mathbf{W}
=
\mathbf{W}_0
+
\frac{\alpha}{r}\mathbf{B}\mathbf{A},
\]
where $\mathbf{A}\in\mathbb{R}^{r\times d_{\mathrm{in}}}$ and $\mathbf{B}\in\mathbb{R}^{d_{\mathrm{out}}\times r}$ are the trainable parameters, $r=16$ is the LoRA rank, and $\alpha=32$ is the scaling factor. For language models, we apply LoRA to \texttt{q\_proj}, \texttt{k\_proj}, \texttt{v\_proj}, \texttt{o\_proj}, \texttt{gate\_proj}, \texttt{up\_proj}, and \texttt{down\_proj}. For vision-language models, the vision encoder is kept frozen, and LoRA is applied only to \texttt{q\_proj}, \texttt{k\_proj}, \texttt{v\_proj}, and \texttt{o\_proj} of the language model.

Inspired by the local checkpoint collection strategy of DnD~\citep{dnd}, we use a validation-guided two-stage protocol. In Stage~1, the adapter is trained with a learning rate of $1\times10^{-4}$, an effective batch size of 16, and a maximum sequence length of 768. We evaluate checkpoints at 40\%, 70\%, and 100\% of the scheduled training budget on the validation split and select the collection anchor according to validation performance. In Stage~2, we resume training from the selected anchor with a newly initialized optimizer and collect 100 consecutive LoRA checkpoints after a short stabilization period, saving one checkpoint per optimization step.

\paragraph{Prompt construction.}
For each architecture--dataset pair, we generate natural-language prompts with Qwen3-VL-32B-Instruct~\citep{qwen3vl}. Generation starts from a base template populated with the model and dataset metadata, which contains the target architecture, task type, and dataset properties. For LoRA tasks, the metadata also includes the task definition and a few examples from the training split. Prompts are generated from five perspectives, specification-oriented, task-centric, data-centric, name-masked, and user-request descriptions, which together cover the three axes of architecture specificity, task granularity, and user intent in Section~\ref{sec:construction}. The name-masked perspective omits the architecture and dataset names and describes the target by its function and data. Generated prompts pass two filters. A consistency check with Qwen3-VL-32B-Instruct compares each prompt against its metadata and removes unsupported or contradictory content. Semantic filtering removes near-duplicate and underspecified prompts, and we manually inspect a random sample of the retained prompts. For each pair we keep 50 validated prompts and split them into 30 training, 10 validation, and 10 test prompts. The prompt split is independent of the task-data split and evaluates generalization to unseen descriptions of the same pair.

\paragraph{Quality control and metadata.}
All collected checkpoints are evaluated using the corresponding validation metric. Failed or numerically unstable checkpoints are discarded, and the collection stage continues until each pool reaches its target size. For each checkpoint, we record its architecture, dataset or task condition, training configuration, optimization step, validation performance, and parameter statistics. For LoRA targets, we additionally record the base-model identifier, rank, scaling factor, and target modules.

\paragraph{Checkpoint pool statistics.}
Table~\ref{tab:pool_stats} reports the validation performance of representative checkpoint pools. Every pool stays in a narrow band around a working solution. The standard deviation is at most 1.07 points across all listed pools, and the range between Q10 and Q90 is 0.30 mIoU for VOC2012 SegFormer, 1.27 points for SST-2 BERT-tiny, and 2.44 points for GSM8K on Qwen3-1.7B-Base. The trained model in the main tables is the best validation checkpoint from the first training stage, and the pool collected after it varies around that point, so the pool maximum stays close to the trained model. These statistics show that each pool provides many working checkpoints of the same target with local variation from optimization, and no pool contains early or failed training states.

\begin{table}[h]
\centering
\footnotesize
\caption{Statistics of representative checkpoint pools. $N$ is the number of evaluated checkpoints. The trained model in Tables~\ref{tab:paramgen_cls} to~\ref{tab:paramgen_mllm_rl} is the best validation checkpoint from the first training stage, and the collected pool varies around it.}
\label{tab:pool_stats}
\resizebox{\textwidth}{!}{%
\begin{tabular}{lllrrrrrrrr}
\toprule
\textbf{Task} & \textbf{Dataset / Architecture} & \textbf{Metric} & \textbf{N} & \textbf{Mean} & \textbf{Std.} & \textbf{Q10} & \textbf{Q50} & \textbf{Q90} & \textbf{Min} & \textbf{Max} \\
\midrule
Text cls. & SST-2 / MLP & Acc & 200 & 81.04 & 0.46 & 80.49 & 81.02 & 81.65 & 79.59 & 82.11 \\
 & SST-2 / BERT-tiny & Acc & 200 & 82.58 & 0.48 & 81.88 & 82.68 & 83.15 & 81.08 & 83.72 \\
\midrule
Image seg. & Oxford-Pet / MNV3 & mIoU & 200 & 69.72 & 0.42 & 69.06 & 69.88 & 70.12 & 68.06 & 70.27 \\
 & VOC2012 / SegFormer & mIoU & 200 & 67.71 & 0.11 & 67.56 & 67.71 & 67.86 & 67.38 & 67.96 \\
\midrule
Math (LoRA) & GSM8K  / Qwen3-1.7B-Base & Acc & 100 & 77.30 & 0.99 & 76.19 & 77.15 & 78.63 & 75.63 & 79.27 \\
 & MATH / Qwen3-1.7B-Base & Acc & 100 & 66.28 & 0.86 & 65.24 & 66.30 & 67.26 & 64.80 & 68.40 \\
 & GSM8K / Llama-3.2-3B & Acc & 100 & 57.69 & 1.07 & 56.34 & 57.59 & 59.30 & 55.20 & 60.44 \\
\midrule
Code (LoRA) & KodCode Data-Structure / Qwen3-1.7B-Base & pass@1 & 100 & 66.04 & 0.75 & 65.40 & 66.00 & 67.24 & 64.60 & 67.60 \\
 & KodCode LeetCode / Qwen3-1.7B-Base & pass@1 & 100 & 32.04 & 0.91 & 30.96 & 32.00 & 33.12 & 30.60 & 34.60 \\
\bottomrule
\end{tabular}%
}
\end{table}


\subsection{Generator Training Configuration}\label{app:generator-config}

\paragraph{P-Diff.}
We follow the released P-Diff training setup and use a 1D-convolutional VAE with encoder channels $[64,128,256,256,32]$ and a 768-dimensional latent representation when the released configuration is directly applicable. For larger target parameter vectors, we use deeper and narrower encoder configurations to control the resulting generator size. We train with AdamW using learning rates of $10^{-4}$ for the diffusion model and $2\times10^{-5}$ for the VAE ($5\times10^{-6}$ for segmentation targets). The default training budget is 2K VAE steps followed by 8K diffusion steps; for LoRA targets, we use 3K and 20K steps, respectively. Batch sizes range from 1 to 8 across target configurations. Target-specific settings are reported in Table~\ref{tab:cfg-pdiff}.

\begin{table}[h]
\centering
\small
\setlength{\tabcolsep}{4pt}
\caption{P-Diff configurations used in our experiments. $P$ denotes the number of generated scalars. Steps report autoencoder and diffusion training steps.}
\label{tab:cfg-pdiff}
\resizebox{\textwidth}{!}{%
\begin{tabular}{lrlrrl}
\toprule
\textbf{Target} & \textbf{$P$} & \textbf{Encoder channels / latent} &
\textbf{Generator} & \textbf{Batch} & \textbf{Steps} \\
\midrule

CIFAR-10 / CNN-mini
& 0.003M
& $[64,128,256,256,32]$ / 768
& 249M
& 8
& 2K + 8K \\

Oxford-Pet / ViT-mini
& 1.245M
& $[64,128,256,256,32]$ / 768
& 1.93B
& 4
& 2K + 8K \\

VOC2012 / SegFormer
& 27.36M
& $[16,32,64,128,256,256,256,8]$ / 2048
& 3.54B
& 1
& 2K + 8K \\

\bottomrule
\end{tabular}%
}
\end{table}

\paragraph{RPG.}

We follow the released RPG training setup and use a Mamba backbone with a 1D-convolutional diffusion head. We train with AdamW, cosine learning-rate decay, and no weight decay. The backbone width, state size, batch size, learning rate, and training budget are configured for each target; the LoRA setting additionally uses four Mamba layers and a wider diffusion head. target-specific configurations are reported in Table~\ref{tab:cfg-rpg}.

\begin{table}[h]
\centering
\small
\setlength{\tabcolsep}{4pt}
\caption{RPG configurations used in our experiments.
$P$ denotes the number of generated scalars and $d$ the backbone width.}
\label{tab:cfg-rpg}
\resizebox{\textwidth}{!}{%
\begin{tabular}{lrlrrrl}
\toprule
\textbf{Target} & \textbf{$P$} & \textbf{Width / state size} &
\textbf{Generator} & \textbf{Batch} & \textbf{LR} & \textbf{Steps} \\
\midrule

CIFAR-10 / CNN-mini
& 0.003M
& $256$ / $32$
& 1.22M
& 8
& $1\times10^{-4}$
& 30K \\

CIFAR-10 / ViT-mini
& 0.268M
& $2048$ / $128$
& 61.2M
& 4
& $3\times10^{-5}$
& 10K \\

Oxford-Pet / ViT-mini
& 1.245M
& $2048$ / $128$
& 61.2M
& 4
& $3\times10^{-5}$
& 8K \\

VOC2012 / SegFormer-B2
& 27.36M
& $8192$ / $128$
& 953M
& 8
& $3\times10^{-5}$
& 8K \\

Qwen3-1.7B-Base / LoRA
& 17.43M
& $4096$ / $256$ (4 layers)
& 451M
& 2
& $3\times10^{-5}$
& 120K \\
\bottomrule
\end{tabular}%
}
\end{table}

\paragraph{D2NWG.}
We follow the released three-stage D2NWG training pipeline, consisting of a weight VAE,
a dataset encoder, and a conditional latent-diffusion model. We use a
$4\times4\times4$ latent representation with KL weight $10^{-6}$ and a diffusion UNet
with 128 base channels, channel multipliers $[1,2]$, two residual blocks per level, and
$T{=}1024$. For larger target parameter vectors, we use a narrower VAE with 32 base
channels and linear lifting to $2\times16\times16$. We train the VAE with Adam using a
learning rate of $10^{-3}$, the dataset encoder with AdamW at $4\times10^{-4}$, and the
diffusion model with AdamW at $5\times10^{-5}$ with 1K warmup steps.
Representative target-specific settings are reported in Table~\ref{tab:cfg-d2nwg}.
\begin{table}[h]
\centering
\small
\setlength{\tabcolsep}{4pt}
\caption{D2NWG configurations used in our experiments.
$P$ denotes the number of generated scalars.}
\label{tab:cfg-d2nwg}
\resizebox{\textwidth}{!}{%
\begin{tabular}{lrlll}
\toprule
\textbf{Target} & \textbf{$P$} &
\textbf{VAE latent} & \textbf{VAE} & \textbf{Diffusion} \\
\midrule

CIFAR-10 / CNN-mini
& 0.003M
& $4\times4\times4$
& 32 base channels
& 128 base channels, $[1,2]$ \\

CIFAR-10 / ResNet-mini
& 0.172M
& $4\times4\times4$
& 32 base channels
& 128 base channels, $[1,2]$ \\

\bottomrule
\end{tabular}%
}
\end{table}

\paragraph{TINA.}
We re-implement TINA following the configuration described in the paper, using a
text-conditioned diffusion transformer over weight tokens. Target weights are standardized
per layer and partitioned into layer-local chunks, while task descriptions are encoded by a
frozen CLIP ViT-B/32 text encoder. For vision and text-classification targets, we use a
transformer with width 512, depth 8, and 8 attention heads; for LoRA targets, we use width
1024, depth 12, and 16 heads. We train with AdamW using a learning rate of
$4\times10^{-4}$, 200 warmup steps followed by cosine decay, weight decay $0.01$,
gradient clipping at 0.1, and batch sizes of 4--32 for 300--500 epochs.
We use $T{=}1000$ diffusion steps, min-SNR weighting with $\gamma{=}5$, and EMA with
decay 0.999. Target-specific settings are reported in Table~\ref{tab:cfg-tina}.

\begin{table}[h]
\centering
\small
\setlength{\tabcolsep}{4pt}
\caption{Representative TINA configurations used in our experiments.
$P$ denotes the number of generated scalars. Generator size excludes the frozen
CLIP text encoder.}
\label{tab:cfg-tina}
\resizebox{\textwidth}{!}{%
\begin{tabular}{lrlrrl}
\toprule
\textbf{Target} & \textbf{$P$} & \textbf{Chunk / width / depth / heads} &
\textbf{Generator} & \textbf{Batch} & \textbf{Epochs} \\
\midrule

CIFAR-10 / CNN-mini
& 0.003M
& 128 / 512 / 8 / 8
& 56.7M
& 32
& 300 \\

CIFAR-10 / ViT-mini
& 0.268M
& 512 / 512 / 8 / 8
& 58.1M
& 16
& 300 \\

Qwen3-1.7B-Base / LoRA
& 17.43M
& 4096 / 1024 / 12 / 16
& 345.7M
& 4
& 500 \\

Llama-3.2-3B / LoRA
& 24.31M
& 4096 / 1024 / 12 / 16
& 349.1M
& 4
& 305 \\
\bottomrule
\end{tabular}%
}
\end{table}


\paragraph{SANE.}
We follow the released SANE pretraining recipe and use a GPT-2-style transformer
autoencoder with width 1024, 8 heads, and a 128-d latent per token. The autoencoder does not scale directly with the full
target parameter dimensionality; for larger targets, we increase the token size
according to the widest layer and use 6--7 transformer layers, a window size of 128,
and batch size 16. We train with AdamW using a learning rate of $10^{-4}$ with a
one-cycle schedule, weight decay $3\times10^{-9}$, and a contrastive-loss weight of
0.01--0.05 for 60--80 epochs. Permutation augmentation is not used.
Target-specific settings are reported in Table~\ref{tab:cfg-sane}.

\begin{table}[h]
\centering
\small
\setlength{\tabcolsep}{4pt}
\caption{Representative SANE configurations used in our experiments.
$P$ denotes the number of generated scalars. All configurations use width 1024,
8 heads, and a 128-d latent per token.}
\label{tab:cfg-sane}
\resizebox{\textwidth}{!}{%
\begin{tabular}{lrlrrl}
\toprule
\textbf{Target} & \textbf{$P$} & \textbf{Token size / layers} &
\textbf{Generator} & \textbf{Batch} & \textbf{Epochs} \\
\midrule

CIFAR-10 / ViT-mini
& 0.268M
& 769 / 6
& $\approx$153M
& 16
& 80 \\

Oxford-Pet / ViT-mini
& 1.245M
& 1152 / 6
& $\approx$154M
& 16
& 80 \\

VOC2012 / SegFormer-B2
& 27.36M
& 4097 / 7
& $\approx$185M
& 16
& 60 \\

\bottomrule
\end{tabular}%
}
\end{table}


\paragraph{HyperTransformer.}
We re-implement HyperTransformer in PyTorch following the original paper, using a transformer width of 64, 2 attention heads, and 3 layers. The support set contains 5 images per class for classification and 10 images for segmentation. We train with AdamW using a learning rate of $10^{-3}$, weight decay $10^{-4}$, and gradient clipping at 1.0, for 20K steps on classification and 10K steps on segmentation. Normalization layers in segmentation targets are not generated and are learned jointly with the generator. We evaluate HyperTransformer only on compatible small targets; larger or structurally more complex targets are marked as not scalable. Representative settings are reported in Table~\ref{tab:cfg-ht}.

\begin{table}[h]
\centering
\small
\setlength{\tabcolsep}{4pt}
\caption{Representative HyperTransformer configurations used in our experiments.
$P$ denotes the number of target parameters. Both configurations use a transformer
with width 64, 2 attention heads, and 3 layers.}
\label{tab:cfg-ht}
\resizebox{\textwidth}{!}{%
\begin{tabular}{lrlrrl}
\toprule
\textbf{Target} & \textbf{$P$} & \textbf{Support set} &
\textbf{Generator} & \textbf{Query batch} & \textbf{Steps} \\
\midrule

CIFAR-10 / CNN-mini
& 0.003M
& $10 \times 5$
& 0.46M
& 128
& 20K \\

Oxford-Pet / UNet
& 0.23M
& 10 images
& 0.91M
& 4
& 10K \\

\bottomrule
\end{tabular}%
}
\end{table}


\paragraph{DnD.}
We follow the released DnD implementation, including its conditioning, LoRA tokenization, and cascaded hyper-convolutional decoder. Each condition contains 128 unlabeled task prompts encoded by a frozen MiniLM sentence encoder, and rank-16 LoRA parameters are partitioned into $16\times256$ weight tokens. We train with AdamW using a learning rate of $3\times10^{-4}$ with cosine decay, weight decay $0.01$, gradient clipping at 1.0, and batch size 4. Exact target-specific configurations are reported in Table~\ref{tab:cfg-dnd}.

\begin{table}[h]
\centering
\small
\setlength{\tabcolsep}{4pt}
\caption{Representative DnD configurations used in our experiments.
$P$ denotes the number of generated scalars. Both targets use rank-16 LoRA adapters.
Generator size excludes the frozen sentence encoder.}
\label{tab:cfg-dnd}
\resizebox{\textwidth}{!}{%
\begin{tabular}{lrlrrl}
\toprule
\textbf{Target} & \textbf{$P$} & \textbf{Tokens / decoder} &
\textbf{Generator} & \textbf{Batch} & \textbf{Steps} \\
\midrule

Qwen3-1.7B-Base / LoRA
& 17.43M
& $4256\times(16\times256)$ / 1024-d, conv $[256,256,384,384]$
& 1.12B
& 4
& 18K \\

Llama-3.2-3B / LoRA
& 24.31M
& $5936\times(16\times256)$ / 1024-d, conv $[256,256,384,384]$
& 1.56B
& 4
& 14K \\
\bottomrule
\end{tabular}%
}
\end{table}


\paragraph{T2L.}
We use the official T2L implementation with its supervised fine-tuning recipe and the medium (M) hypernetwork variant, with a residual MLP trunk of hidden size 512 and depth 4, 64-dimensional layer and module embeddings, and per-module output heads with a 256-dimensional bottleneck. Task descriptions are embedded with a frozen gte-large-en-v1.5 encoder. We generate rank-16 LoRA adapters for the target linear layers to match the target LoRA pool. We train with AdamW using a learning rate of $10^{-4}$, 200 warmup steps followed by cosine decay, no weight decay, gradient clipping at 1.0, and batch size 8, for 25K steps. Representative target-specific settings are reported in Table~\ref{tab:cfg-t2l}.

\begin{table}[h]
\centering
\small
\setlength{\tabcolsep}{4pt}
\caption{Representative T2L configurations used in our experiments.
$P$ denotes the number of generated scalars. Both targets use rank-16 LoRA adapters
on all linear layers. Generator size excludes the frozen base model and description encoder.}
\label{tab:cfg-t2l}
\resizebox{\textwidth}{!}{%
\begin{tabular}{lrlrrl}
\toprule
\textbf{Target} & \textbf{$P$} & \textbf{Hypernetwork} &
\textbf{Generator} & \textbf{Batch} & \textbf{Steps} \\
\midrule
Qwen3-1.7B / LoRA
& 17.43M
& M variant: hidden 512, depth 4, bottleneck 256
& 164M
& 8
& 25K \\

Llama-3.2-3B / LoRA
& 24.31M
& M variant: hidden 512, depth 4, bottleneck 256
& 227M
& 8
& 25K \\
\bottomrule
\end{tabular}%
}
\end{table}

\paragraph{\method.}
We use the \method token VAE with an approximately 225M-parameter generator budget for
large targets. Each checkpoint is standardized and partitioned layer-wise into tokens of
width 2048 with structural embeddings for layer index, within-layer position, and parameter
type. The VAE uses a four-stage 1D-convolutional encoder--decoder with channels
$[64,128,256,256]$ and kernel size 7. The latent width is adjusted according to target
dimensionality to control the resulting generator size. We train with AdamW using a learning
rate of $2\times10^{-5}$, 10 warmup epochs followed by cosine decay, no weight decay,
gradient clipping at 1.0, KL weight 0.05, and batch size 2 for 200 epochs. In the second stage, prompts and optional data samples are encoded by a frozen Qwen3-VL-8B-Instruct, and a two-layer MLP projector maps the embedding to the VAE latent. Target-specific settings are reported in Table~\ref{tab:cfg-lpg}.

\begin{table}[h]
\centering
\small
\setlength{\tabcolsep}{4pt}
\caption{Representative \method configurations used in our experiments.
$P$ denotes the number of generated scalars. Both configurations use token width 2048
and encoder channels $[64,128,256,256]$.}
\label{tab:cfg-lpg}
\resizebox{\textwidth}{!}{%
\begin{tabular}{lrlrrl}
\toprule
\textbf{Target} & \textbf{$P$} & \textbf{Tokens / latent} &
\textbf{Generator} & \textbf{Batch} & \textbf{Epochs} \\
\midrule

TinyImageNet / ResNet-18
& 11.27M
& 5{,}584 / 1280
& 236M
& 2
& 200 \\

VOC2012 / SegFormer-B2
& 27.36M
& 13{,}570 / 512
& 227M
& 2
& 200 \\
\bottomrule
\end{tabular}%
}
\end{table}

\paragraph{WSP.}
WSP is a new paradigm that leverages the reasoning capability of LLMs to write and modify model weights directly. %
We run GPT-6 Astra through the Codex CLI with all built-in tools disabled, using the \texttt{xhigh} reasoning effort for full-parameter targets and \texttt{max} for LoRA targets. 
Our multi-turn agent loop and prompts are adapted from the open-source replication by Khajavi\footnote{\url{https://github.com/MatinKhajavi/Weight-Space-Programming}}, and the task instructions are adapted from the original materials of \citet{takehi2026weightspace}.

\textbf{Setting.} The prompt specifies the dataset and class names, the input normalization, the formula and tensor shape of every layer, and the scoring rule. All tensors start from zero, and no pretrained weights are provided. 
In each turn, the model either submits a Python code block, which runs in a sandbox to compute and save weights, or requests a pass. 
Each pass runs the current network on a fixed subset of the training data and returns only summary statistics. After the last pass, the network is scored once on the full test set.

\textbf{Rules.} The prompt forbids (a) gradient descent or any other training, (b) running the network outside the pass tool, and (c) internet access. We additionally scan all sandbox code of every run and find no violation of these rules.

\textbf{Task-specific settings.} WSP runs 10 passes for non-LoRA tasks and 25 passes for LoRA adaptation. For each target, we run WSP five times independently, matching the five training seeds in generation experiments, and report the mean and sample standard deviation.

\subsection{Evaluation Protocol}
\label{app:evaluation-protocol}

\paragraph{Common evaluation setup.}
For each architecture--dataset pair, all methods generate parameters for the same target
model and are evaluated on the same downstream test set. We evaluate the generated
parameters directly using the task-specific metric: accuracy for image and text
classification, mIoU and Dice for segmentation, Pass@1 for mathematical reasoning and
code generation, accuracy for multimodal understanding, and mean episodic return for
reinforcement learning. The corresponding fully trained target model is reported as
\textit{Trained Model} to indicate the performance of the parameter pool from which the
generator is learned.

\paragraph{Conditioning and data splits.}
Each method retains the conditioning interface defined by its original design.
Prompt-conditioned methods are trained using the training prompt split and evaluated on
held-out prompt descriptions for the same architecture--dataset pair. Data-conditioned
methods obtain their conditioning examples from the corresponding task data according to
their original interface, while unconditional methods receive no conditioning input.
Thus, methods share the same target models, checkpoint pools, and downstream evaluation
sets, while differing only in the form of conditioning required by their design. Prompt
splits are performed independently of the underlying task-data splits.

\paragraph{Repeated evaluation.}
Each generator is trained with five random seeds. For stochastic generators, we sample
10 generated parameter sets from each trained generator and report the mean and standard
deviation over the resulting 50 evaluations. For deterministic generators, results are
aggregated across the five independently trained seeds. All generated models are evaluated
with the same downstream evaluation pipeline and decoding settings within each target
task. Method-specific sampling schedules and generator training configurations are fixed
across repeated evaluations and are detailed in
Appendix~\ref{app:generator-config}.

\paragraph{Model selection and reporting.}
Generator checkpoints are selected without using the downstream test set. When a method
defines a validation criterion, we use its corresponding validation objective; otherwise,
we use the fixed training budget specified for that method. The reported metric is always
the downstream performance of the generated parameters rather than reconstruction error
in parameter space. This separates the training objective of a generator from the
functional metric used to compare methods.

\paragraph{Unsupported settings.}
We use \textbf{n.s.} (not scalable) when a method cannot be extended to a target through
configuration changes alone and instead requires manual redesign of its generation
architecture or target-specific generation modules. We use \ding{55}
(structurally incompatible) when a method cannot generate the required parameter type by
design, such as a LoRA-only generator applied to a full-parameter target. These labels are
determined by the method interface and implementation requirements, rather than by poor downstream performance.

\section{Discussion}
\label{app:discussion}

\subsection{Scope of \ours Compared with the GHN Family and PorTAL}
\label{app:scope}

We discuss the relation between \ours and GHN-2~\citep{ghn2}, GHN-3~\citep{ghn3}, LoGAH~\citep{zhou2025logah}, TAL~\citep{tal}, and PorTAL~\citep{portal2026ramplabs,portal}. These works make important advances in parameter generation.

These methods address a critical but different research problem from \ours. Methods in the GHN family take \textbf{arbitrary combinations of primitive neural operations} as input, such as \texttt{max\_pool} and \texttt{concat}, and generate their parameters for a \textbf{predefined task}, primarily serving as tools for neural architecture search and parameter initialization. In contrast, \ours focuses on evaluating general-purpose parameter generators that, once trained, can generate parameters for a \textbf{predefined set of architectures} (e.g., ResNet and LSTM) across \textbf{diverse task types} from prompt descriptions. For instance, GHN searches computational graphs for image classification given a set of operations, while \ours requires the model to generate ResNet / LSTM / LoRA for image / text / reasoning tasks. This difference in motivation places the GHN family outside the scope of our benchmark. We summarize the differences between the GHN family and \ours in Table~\ref{tab:ghn_scope}.

Similarly, PorTAL ports LoRA adapters across different base LLMs, but it requires training a latent for each new task and a converter for each new base LLM. In contrast, \ours encourages parameter generators that, once trained, generate parameters for new tasks without additional training. We further evaluate the GHN family and PorTAL in Appendix~\ref{app:ghn}.

\begin{table}[h]
\centering
\caption{Differences between the GHN family and \ours.}
\label{tab:ghn_scope}
\small
\begin{adjustbox}{max width=\textwidth}
\begin{tabular}{lccc}
\toprule
& Computation Graph & Primitive Operations & Task \\
\midrule
GHN Family & Topology variants & Fixed primitive set & Train for each task \\
\ours & A predefined set of architectures & Unlimited & Train once for diverse tasks \\
\bottomrule
\end{tabular}
\end{adjustbox}
\end{table}

\subsection{Categorization of Parameter Generation Methods}
\label{app:category}

Our categorization criterion is solely based on the generation mechanism without considering the conditioning types among three different categories. Diffusion-based methods generate parameters through iterative denoising, and hypernetwork-based methods generate parameters in a single forward pass. We further distinguish LLM-conditioned methods, NeuroGen, WSP, and our proposed \method, which leverage the capability of LLMs to understand the tasks or to read and write the target weights directly. This category also motivates future research on enabling LLMs to understand the parameter space.

\subsection{Choice of Evaluation Settings}
\label{app:setting}

We purposely choose moderate difficulty for \ours. These moderate difficulty settings already expose clear limitations of existing methods. Even when learning only a single parameter distribution, the strongest method, RPG, only achieves on average 47.6\% of the trained model performance on large segmentation models in VOC2012, leaving enough improving space for the future development. On the other hand, an extremely difficult benchmark will impede development, where every method only obtains near-zero performance.

In addition, we purposely include moderate-scale datasets. This design helps fast development, validation of future comparisons on the datasets, and is especially helpful for researchers with limited computational resources. Nevertheless, our benchmark maintains the full spectrum of parameter generation settings, covering seven task domains, 41 architectures, and target sizes from 0.003M to 43M parameters. We further evaluate the methods on ImageNet-1K with ViT-Base in Appendix~\ref{app:imagenetvit}.

\subsection{Training Budgets across Methods}
\label{app:budget}

\textit{The training budgets differ across methods since we follow the original training configuration of each method and adjust it based on the target model size.} We follow most of the settings from their original code bases and papers. However, modifications are required when the target model and its corresponding configuration do not appear in those sources. For example, the generator size of P-Diff grows linearly with the target parameter size under the same configuration, as shown in Table~\ref{tab:pdiff_budget}. The generator of P-Diff scales from 1.93B to 6.48B parameters as the target grows from 1.245M to 4.215M parameters, so the training budgets differ across methods because of their generator designs.

\begin{table}[h]
\centering
\caption{Generator size of P-Diff under the same configuration for targets of different sizes.}
\label{tab:pdiff_budget}
\small
\begin{tabular}{lccc}
\toprule
Target & Params & Encoder Channels & Generator Size \\
\midrule
Oxford-Pet / ViT-mini & 1.245M & [64, 128, 256, 256, 32] & 1.93B \\
CIFAR-10 / MNV3 & 4.215M & [64, 128, 256, 256, 32] & 6.48B \\
\bottomrule
\end{tabular}
\end{table}

\subsection{Interpreting Cross-Task Generalization Results}
\label{app:interpret}

In the cross-task generalization study in Section~\ref{sec:crosstask}, some methods also perform poorly on seen tasks. The primary difficulty in these settings is learning the parameter distributions of the seen tasks. On CIFAR-10 Binary Pairs and Mini-ImageNet 10-way, the target is the full parameters of a 4-layer CNN with about 153K parameters. On CIFAR-10 Binary Subset, the target is only the classification head of ViT-Tiny with 37,440 parameters on a frozen pretrained backbone, so the checkpoints of each task concentrate in a narrow region and most methods fit the seen tasks well. Therefore, fitting complex parameter distributions remains a core challenge, and the unseen-task results reflect cross-task generalization only when the seen tasks are fitted well.

\subsection{Per-Domain Performance of \method and Baselines}
\label{app:perdomain}

We provide the average performance of each method in each domain in Table~\ref{tab:perdomain}. The per-domain summary table shows that: 
\begin{enumerate}
    \item RPG achieves the best average performance on image classification, text classification, and image segmentation.

    \item LoRAGen achieves the best average performance on LoRA adaptation.

    \item WSP achieves the best average performance on reinforcement learning, followed by NeuroGen.
    
    \item LPG achieves the 2nd-best performance on image classification and image segmentation, the 3rd-best on text classification, the 8th-best on LoRA adaptation, and the 5th-best on reinforcement learning.
\end{enumerate}

\begin{table}[h]
\centering
\caption{Per-domain summary of average performance over the settings in Tables~\ref{tab:paramgen_cls} to~\ref{tab:paramgen_mllm_rl}. \textbf{Bold} indicates the best result among generation methods.}
\label{tab:perdomain}
\small
\begin{adjustbox}{max width=\textwidth}
\begin{tabular}{lccccc}
\toprule
Method & Image Classification & Text Classification & Image Segmentation & LoRA Adaptation & Reinforcement Learning \\
\midrule
Trained Model & 70.37 & 71.30 & 69.79 & 59.10 & 75.33 \\
\midrule
P-Diff & 30.90 & 41.63 & 35.66 & 41.34 & -168.96 \\
RPG & \textbf{62.33} & \textbf{70.03} & \textbf{45.87} & 56.90 & -82.65 \\
D2NWG & 30.69 & 42.48 & 30.53 & 41.84 & -17.16 \\
TINA & 31.41 & 45.91 & 35.94 & 53.84 & -371.59 \\
LoRAGen & -- & -- & -- & \textbf{58.15} & -- \\
SANE & 24.92 & 47.38 & 34.41 & 55.63 & -115.09 \\
DnD & -- & -- & -- & 56.43 & -- \\
T2L & -- & -- & -- & 55.01 & -- \\
NeuroGen & 20.00 & 35.56 & 36.77 & 57.36 & 36.90 \\
WSP (GPT-6 Astra) & 19.88 & 68.03 & 38.72 & 49.22 & \textbf{92.52} \\
\method & 42.71 & 49.38 & 42.93 & 51.75 & -100.27 \\
\bottomrule
\end{tabular}
\end{adjustbox}
\end{table}



\section{Additional Experiments}

\subsection{Shared-encoder Control Comparison}
\label{app:encoder}

To separate the generator design from the encoder quality, we replace the original encoders of the prompt-conditioned baselines with the shared Qwen3-VL-8B~\citep{qwen3vl} encoder used by \method, including \textit{CLIP ViT-B/32}~\citep{clip} for TINA and D2NWG, 
\textit{gte-large-en-v1.5}~\citep{gte1,gte2} (denoted as gte-large) for T2L, and Sentence-BERT~\citep{sentence-bert} (\textit{all-MiniLM-L6-v2} specifically, denoted as MiniLM) for DnD. Other settings remain unchanged. The results are shown below:

\paragraph{Image classification on CIFAR-10.}
\begin{center}
\small
\begin{tabular}{llccc}
\toprule
Method & Encoder & CNN & ViT & MNV3 \\
\midrule
Trained Model & -- & 48.46 & 80.63 & 94.38 \\
TINA & CLIP ViT-B/32 & 46.79 $\pm$ 0.02 & 80.25 $\pm$ 0.01 & 12.58 $\pm$ 1.17 \\
TINA & Qwen3-VL-8B & 47.06 $\pm$ 0.09 & 80.44 $\pm$ 0.90 & 10.10 $\pm$ 1.54 \\
D2NWG & CLIP ViT-B/32 & 48.91 $\pm$ 0.34 & 79.36 $\pm$ 0.63 & 10.00 $\pm$ 0.00 \\
D2NWG & Qwen3-VL-8B & 48.96 $\pm$ 0.30 & 79.56 $\pm$ 0.37 & 10.00 $\pm$ 0.00 \\
\method & Qwen3-VL-8B & 48.21 $\pm$ 0.14 & 79.44 $\pm$ 0.20 & 90.32 $\pm$ 3.82 \\
\bottomrule
\end{tabular}
\end{center}

\paragraph{Text classification on SST-2.}

\begin{center}
\small
\begin{tabular}{llccc}
\toprule
Method & Encoder & MLP & RNN & BERT \\
\midrule
Trained Model & -- & 81.42 & 81.19 & 84.40 \\
TINA & CLIP ViT-B/32 & 80.77 $\pm$ 0.03 & 81.25 $\pm$ 0.05 & 64.18 $\pm$ 0.06 \\
TINA & Qwen3-VL-8B & 80.99 $\pm$ 0.42 & 81.78 $\pm$ 0.53 & 63.90 $\pm$ 1.22 \\
D2NWG & CLIP ViT-B/32 & 81.18 $\pm$ 0.17 & 81.00 $\pm$ 0.08 & 49.89 $\pm$ 0.83 \\
D2NWG & Qwen3-VL-8B & 80.78 $\pm$ 0.23 & 81.14 $\pm$ 0.06 & 50.01 $\pm$ 1.03 \\
\method & Qwen3-VL-8B & 80.34 $\pm$ 0.14 & 78.34 $\pm$ 0.14 & 84.17 $\pm$ 0.36 \\
\bottomrule
\end{tabular}
\end{center}

\paragraph{Image segmentation on Oxford-IIIT Pet.}
\begin{center}
\small
\begin{tabular}{llccc}
\toprule
Method & Encoder & UNet & MNV3 & ViT \\
\midrule
Trained Model & -- & 56.41 & 70.39 & 65.74 \\
TINA & CLIP ViT-B/32 & 55.01 $\pm$ 0.27 & 19.20 $\pm$ 0.34 & 62.58 $\pm$ 0.03 \\
TINA & Qwen3-VL-8B & 48.48 $\pm$ 0.10 & 19.24 $\pm$ 0.22 & 62.50 $\pm$ 0.03 \\
D2NWG & CLIP ViT-B/32 & 25.24 $\pm$ 11.69 & 9.96 $\pm$ 0.00 & 62.49 $\pm$ 0.01 \\
D2NWG & Qwen3-VL-8B & 27.56 $\pm$ 8.12 & 10.16 $\pm$ 0.19 & 63.01 $\pm$ 0.06 \\
\method & Qwen3-VL-8B & 53.51 $\pm$ 2.17 & 55.39 $\pm$ 7.41 & 62.60 $\pm$ 1.58 \\
\bottomrule
\end{tabular}
\end{center}

\paragraph{Reinforcement learning on LunarLander-v3.}
\begin{center}
\small
\begin{tabular}{llcc}
\toprule
Method & Encoder & PPO & DQN \\
\midrule
Trained Model & -- & 222.3 & 237.4 \\
TINA & CLIP ViT-B/32 & -293.33 $\pm$ 183.86 & -477.93 $\pm$ 243.15 \\
TINA & Qwen3-VL-8B & -419.74 $\pm$ 233.70 & -681.69 $\pm$ 258.82 \\
D2NWG & CLIP ViT-B/32 & 249.69 $\pm$ 9.28 & -23.39 $\pm$ 45.42 \\
D2NWG & Qwen3-VL-8B & 256.54 $\pm$ 8.12 & 16.91 $\pm$ 40.50 \\
\method & Qwen3-VL-8B & 216.75 $\pm$ 12.36 & -109.10 $\pm$ 42.74 \\
\bottomrule
\end{tabular}
\end{center}

\paragraph{LoRA adaptation on Qwen3-1.7B.}
\begin{center}
\small
\begin{tabular}{llcc}
\toprule
Method & Encoder & GSM8K & HumanEval \\
\midrule
Trained Model & -- & 77.98 & 51.22 \\
DnD & MiniLM & 76.33 $\pm$ 0.55 & 49.71 $\pm$ 1.14 \\
DnD & Qwen3-VL-8B & 76.73 $\pm$ 0.22 & 49.10 $\pm$ 1.22 \\
T2L & gte-large & 77.33 $\pm$ 0.40 & 43.78 $\pm$ 4.08 \\
T2L & Qwen3-VL-8B & 77.25 $\pm$ 0.26 & 43.32 $\pm$ 5.07 \\
\method & Qwen3-VL-8B & 76.56 $\pm$ 0.47 & 47.66 $\pm$ 1.40 \\
\bottomrule
\end{tabular}
\end{center}

The baselines achieve similar downstream performance with the shared Qwen3-VL-8B encoder and with their original encoders. For example, TINA reaches 80.44\% with Qwen3-VL-8B and 80.25\% with CLIP ViT-B/32 on CIFAR-10 ViT, and DnD reaches 76.73\% with Qwen3-VL-8B and 76.33\% with MiniLM on GSM8K.

\subsection{Reproduction for Validating Baseline Adaptations and Experimental Reliability}
\label{app:reproduce}

To validate our reimplementations and modifications, we reproduce P-Diff, TINA, HyperTransformer, and SANE under their original settings and compare the performance under the original settings and our settings on \ours. The results are summarized as follows: 

\begin{enumerate}
    \item We reproduce P-Diff with its official code base on its original targets with both full and partial parameter generation, and compare the original configuration with our configuration on \ours. 

    \item We reproduce TINA on CIFAR-100~\citep{cifar10} with rebuilt p-Models of a 2-layer CNN (5,370 parameters) following the original paper. 

    \item We reproduce HyperTransformer on miniImageNet few-shot classification (5-way) following the original paper. We compare our PyTorch reimplementation with the official TensorFlow codebase. 

    \item We reproduce SANE on its original CIFAR-10 and MNIST model zoos, and compare the original setting with our setting on 9 dataset–architecture pairs in \ours. 
\end{enumerate}

\paragraph{Reproduction of P-Diff.} \textit{Overall, our reproduction of P-Diff matches the reported results.} To illustrate this, we first reproduce P-Diff with its official code base on its original targets with both full and partial parameter generation. As shown in Table~\ref{tab:pdiff_reproduce}, our reproduction of P-Diff obtains 55.91\% on CIFAR-10 ConvNet-mini while the reported result is 55.8\%. Across all five targets, our checkpoint pools and our reproductions show a gap of at most 0.40\% from the reported results, displaying a very small gap between official and our implementation.

\begin{table}[h]
\centering
\caption{Reproduction of P-Diff with its official code base on its original targets. Gaps are computed against the reported results.}
\label{tab:pdiff_reproduce}
\small
\setlength{\tabcolsep}{4pt}
\begin{adjustbox}{max width=\textwidth}
\begin{tabular}{llcccc}
\toprule
Generation Type & Dataset / Architecture & Reported Pool & Our Pool (gap) & Reported & Our Reproduction (gap) \\
\midrule
Full & CIFAR-10 / ConvNet-mini & 56.0 & 55.98 \textbf{(-0.02)} & 55.8 & 55.91 \textbf{(+0.11)} \\
Full & STL-10 / ConvNet-mini & 46.4 & 46.59 \textbf{(+0.19)} & 46.1 & 46.38 \textbf{(+0.28)} \\
Partial & CIFAR-100 / ResNet-18 & 77.4 & 77.33 \textbf{(-0.07)} & 77.9 & 77.50 \textbf{(-0.40)} \\
Partial & CIFAR-100 / ResNet-50 & 78.4 & 78.75 \textbf{(+0.35)} & 78.7 & 78.64 \textbf{(-0.06)} \\
Partial & CIFAR-100 / ViT-Tiny & 86.7 & 86.53 \textbf{(-0.17)} & 86.7 & 86.49 \textbf{(-0.21)} \\
\bottomrule
\end{tabular}
\end{adjustbox}
\end{table}

To validate our adaptation, we further compare the original configuration with our configuration on the targets in \ours. As shown in Table~\ref{tab:pdiff_config}, the original configuration encounters NaN loss or OOM on five targets whose sizes do not appear in the official codebase. After we adjust the channel size and hidden dimension of the generator, the training of P-Diff stabilizes on all five targets, such as 80.28\% on CIFAR-10 ViT compared with 80.63\% for the trained model. On the other four targets, our configuration shows a gap of 0.14\% to 2.02\% from the original configuration, which validates our modification of P-Diff. 

\textit{Together, Table~\ref{tab:pdiff_reproduce} and Table~\ref{tab:pdiff_config} prove that our experimental results and conclusions in our paper are reliable.}

\begin{table}[h]
\centering
\caption{Comparison between the original configuration and our configuration of P-Diff on the targets in \ours. Gaps are computed against the original configuration.}
\label{tab:pdiff_config}
\small
\begin{tabular}{lccc}
\toprule
Dataset / Architecture & Trained Model & Original Configuration & Our Configuration (gap) \\
\midrule
CIFAR-10 / CNN & 48.46 & 48.33 $\pm$ 0.35 & 48.52 $\pm$ 0.18 \textbf{(+0.19)} \\
CIFAR-10 / ResNet & 81.64 & NaN Loss & 75.45 $\pm$ 2.52 \\
CIFAR-10 / ViT & 80.63 & NaN Loss & 80.28 $\pm$ 0.07 \\
SST-2 / RNN & 81.19 & 81.98 $\pm$ 0.16 & 82.12 $\pm$ 0.29 \textbf{(+0.14)} \\
SST-2 / Trans. & 81.77 & NaN Loss & 79.21 $\pm$ 0.32 \\
SST-2 / BERT & 84.40 & OOM & 49.08 $\pm$ 0.00 \\
Oxford-IIIT Pet / UNet & 56.41 & 51.40 $\pm$ 4.99 & 52.67 $\pm$ 3.66 \textbf{(+1.27)} \\
Oxford-IIIT Pet / MNV3 & 70.39 & 29.77 $\pm$ 8.20 & 31.79 $\pm$ 9.93 \textbf{(+2.02)} \\
Oxford-IIIT Pet / ViT & 65.74 & NaN Loss & 63.94 $\pm$ 0.83 \\
\bottomrule
\end{tabular}
\end{table}


\paragraph{Reproduction of TINA.} \textit{Our reimplementation of TINA reaches comparable performance to the p-Models and outperforms Generic and Classifier Selection on both seen and unseen tasks.} Generic denotes the generic model trained on all 100 classes. Classifier Selection selects the classifier weights of the task classes from the generic model without fine-tuning. p-Models are the task-specific classifier models used to train TINA, which are fine-tuned from the generic model on each task. We present our reproduction results in Table~\ref{tab:tina_reproduce}. Compared with the reported results, our reimplementation of TINA reaches 64.57\% on seen tasks and 63.51\% on unseen tasks, while the reported results are 68.35\% and 67.14\%. Our reproduced results show a gap of 3.78\% and 3.63\% on seen and unseen tasks. Since the original paper does not report the performance of its p-Models, our reimplementation cannot be directly compared with the original results. On the other hand, the performance of our reimplementation is close to 65.58\% and 64.47\% of our rebuilt p-Models. It also outperforms Classifier Selection with 63.80\% and 62.62\% and Generic with 30.05\% and 29.59\%. These results support that our reimplementation of TINA is reliable.

\begin{table}[h]
\centering
\caption{Reproduction of TINA on CIFAR-100 with rebuilt p-Models of a 2-layer CNN with 5,370 parameters. Gaps are computed against the reported results.}
\label{tab:tina_reproduce}
\small
\begin{adjustbox}{max width=\textwidth}
\begin{tabular}{lcccc}
\toprule
Method & Reported (Seen) & Reported (Unseen) & Reproduction (Seen) & Reproduction (Unseen) \\
\midrule
Generic & 28.72 & 29.88 & 30.05 & 29.59 \\
Classifier Selection & 64.83 & 64.15 & 63.80 & 62.62 \\
p-Models & not reported & not reported & 65.58 & 64.47 \\
TINA & 68.35 & 67.14 & 64.57 \textbf{(-3.78)} & 63.51 \textbf{(-3.63)} \\
\bottomrule
\end{tabular}
\end{adjustbox}
\end{table}


\paragraph{Reproduction of HyperTransformer.} \textit{Our reimplementation of HyperTransformer matches both the official code base and the reported results.} We reimplement it in PyTorch and extend its generator to support the target models in \ours. We reproduce HyperTransformer on miniImageNet 5-way 1-shot classification following the original paper. Each task contains 5 classes with 1 labeled image per class, and the generator predicts the final logits layer of a 4-layer CNN with 16 channels. As shown in Table~\ref{tab:ht_reproduce}, the official codebase obtains 49.65\% and our reimplementation obtains 49.90\%, while the reported result is 50.2\%. Both results show a gap of less than 0.6\% from the reported result, which supports that our reimplementation of HyperTransformer is reliable.

\begin{table}[h]
\centering
\caption{Reproduction of HyperTransformer on miniImageNet 5-way 1-shot classification with a 4-layer CNN of 16 channels.}
\label{tab:ht_reproduce}
\small
\begin{tabular}{lcc}
\toprule
Version & Training Steps & Test Accuracy \\
\midrule
Reported (16 channels) & not reported & 50.2 \\
Official Code (TensorFlow) & 650K & 49.65 \\
Our Reimplementation (PyTorch) & 650K & 49.90 \\
\bottomrule
\end{tabular}
\end{table}


\paragraph{Reproduction of SANE.} \textit{Our modified setting of SANE matches both the reported results and the original setting.} Our setting differs from the original setting in the released code base in the window size and the permutation augmentation. The original setting uses a window size of 64 and permutation augmentation, while our setting uses a window size of 128 and does not use permutation augmentation. 

We first reproduce SANE on its original CIFAR-10 and MNIST CNN model zoos, comparing the reported results (Reported), SANE trained with the original setting (Reproduction), and SANE trained with our setting (Our Setting). The results on CIFAR-10 are shown in Table~\ref{tab:sane_cifar}. As shown in this table, on the CIFAR-10 model zoo, SANE SUB reaches 57.9\% at epoch 0 in the reported results, while our reproduction obtains 57.4\% and our setting obtains 57.8\%. Across all entries, both our reproduction and our setting show a gap of at most 1.7\% from the reported results.

\begin{table}[h]
\centering
\caption{Reproduction of SANE on its original CIFAR-10 CNN model zoo. tr.\ fr.\ scratch denotes training from scratch. Gaps are computed against the reported results.}
\label{tab:sane_cifar}
\small
\begin{tabular}{clccc}
\toprule
Ep. & Method & Reported & Reproduction (gap) & Our Setting (gap) \\
\midrule
0 & tr.\ fr.\ scratch & $\sim$10 & 9.6 $\pm$ 1.5 & -- \\
0 & SANE KDE30 & 56.3 $\pm$ 0.5 & 56.3 $\pm$ 0.8 \textbf{(0.0)} & 56.2 $\pm$ 1.2 \textbf{(-0.1)} \\
0 & SANE SUB & 57.9 $\pm$ 0.2 & 57.4 $\pm$ 0.8 \textbf{(-0.5)} & 57.8 $\pm$ 0.4 \textbf{(-0.1)} \\
1 & tr.\ fr.\ scratch & 37.2 $\pm$ 1.4 & 36.8 $\pm$ 1.4 & -- \\
1 & SANE KDE30 & 58.2 $\pm$ 0.2 & 58.3 $\pm$ 0.4 \textbf{(+0.1)} & 58.4 $\pm$ 0.5 \textbf{(+0.2)} \\
1 & SANE SUB & 59.1 $\pm$ 0.3 & 58.4 $\pm$ 0.6 \textbf{(-0.7)} & 57.6 $\pm$ 0.8 \textbf{(-1.5)} \\
5 & tr.\ fr.\ scratch & 48.5 $\pm$ 1.0 & 47.5 $\pm$ 1.2 & -- \\
5 & SANE KDE30 & 58.8 $\pm$ 0.4 & 59.0 $\pm$ 0.5 \textbf{(+0.2)} & 59.0 $\pm$ 0.4 \textbf{(+0.2)} \\
5 & SANE SUB & 59.6 $\pm$ 0.3 & 59.0 $\pm$ 0.5 \textbf{(-0.6)} & 58.3 $\pm$ 0.6 \textbf{(-1.3)} \\
25 & tr.\ fr.\ scratch & 57.2 $\pm$ 0.8 & 57.7 $\pm$ 0.9 & -- \\
25 & SANE KDE30 & 60.2 $\pm$ 0.6 & 61.9 $\pm$ 0.4 \textbf{(+1.7)} & 61.9 $\pm$ 0.5 \textbf{(+1.7)} \\
25 & SANE SUB & 61.2 $\pm$ 0.1 & 61.7 $\pm$ 0.6 \textbf{(+0.5)} & 61.1 $\pm$ 0.7 \textbf{(-0.1)} \\
\bottomrule
\end{tabular}
\end{table}

We then repeat the same comparison on the MNIST model zoo, where Reproduction uses the official configuration and Our Setting uses our modified configuration. As shown in Table~\ref{tab:sane_mnist}, the MNIST model zoo shows similar results. Both our reproduction and our setting show a gap of at most 1.1\% from the reported results, which further supports that our reproduction of SANE is accurate. 

\begin{table}[h]
\centering
\caption{Reproduction of SANE on its original MNIST CNN model zoo. tr.\ fr.\ scratch denotes training from scratch. Gaps are computed against the reported results.}
\label{tab:sane_mnist}
\small
\begin{tabular}{clccc}
\toprule
Ep. & Method & Reported & Reproduction (gap) & Our Setting (gap) \\
\midrule
0 & tr.\ fr.\ scratch & $\sim$10 & 10.0 $\pm$ 0.6 & -- \\
0 & SANE KDE30 & 84.8 $\pm$ 0.8 & 84.6 $\pm$ 1.0 \textbf{(-0.2)} & 85.1 $\pm$ 0.5 \textbf{(+0.3)} \\
0 & SANE SUB & 86.7 $\pm$ 0.8 & 85.8 $\pm$ 1.1 \textbf{(-0.9)} & 85.6 $\pm$ 1.0 \textbf{(-1.1)} \\
1 & tr.\ fr.\ scratch & 20.6 $\pm$ 1.6 & 20.0 $\pm$ 1.6 & -- \\
1 & SANE KDE30 & 85.5 $\pm$ 0.8 & 86.1 $\pm$ 0.6 \textbf{(+0.6)} & 86.2 $\pm$ 0.6 \textbf{(+0.7)} \\
1 & SANE SUB & 87.5 $\pm$ 0.6 & 87.2 $\pm$ 1.0 \textbf{(-0.3)} & 86.8 $\pm$ 1.0 \textbf{(-0.7)} \\
5 & tr.\ fr.\ scratch & 36.7 $\pm$ 5.2 & 34.0 $\pm$ 4.7 & -- \\
5 & SANE KDE30 & 87.5 $\pm$ 0.7 & 87.9 $\pm$ 0.6 \textbf{(+0.4)} & 87.9 $\pm$ 0.6 \textbf{(+0.4)} \\
5 & SANE SUB & 89.0 $\pm$ 0.4 & 88.9 $\pm$ 0.8 \textbf{(-0.1)} & 88.5 $\pm$ 1.0 \textbf{(-0.5)} \\
25 & tr.\ fr.\ scratch & 83.3 $\pm$ 2.6 & 81.0 $\pm$ 4.4 & -- \\
25 & SANE KDE30 & 92.0 $\pm$ 0.3 & 91.6 $\pm$ 0.8 \textbf{(-0.4)} & 91.6 $\pm$ 0.7 \textbf{(-0.4)} \\
25 & SANE SUB & 92.3 $\pm$ 0.4 & 92.2 $\pm$ 0.6 \textbf{(-0.1)} & 92.3 $\pm$ 0.7 \textbf{(0.0)} \\
\bottomrule
\end{tabular}
\end{table}

We then compare the original setting with our setting on 9 dataset–architecture pairs in \ours (in Table~\ref{tab:sane_bench}). On both model zoos, our reproduction matches the reported results. For example, at epoch 0 on CIFAR-10, SANE KDE30 achieves 56.3\% in the reported results, 56.3\% in our reproduction, and 56.2\% with our setting. On all 9 dataset–architecture pairs in \ours, our setting also achieves similar performance to the original setting. These results support that our modified settings of SANE are reliable.

\begin{table}[h]
\centering
\caption{Comparison between the original setting and our setting of SANE on 9 dataset--architecture pairs in \ours. Gaps are computed against the original setting.}
\label{tab:sane_bench}
\small
\begin{tabular}{lccc}
\toprule
Dataset / Architecture & Trained Model & Original Setting & Our Setting (gap) \\
\midrule
CIFAR-10 / CNN & 48.46 & 47.31 $\pm$ 0.56 & 47.27 $\pm$ 0.98 \textbf{(-0.04)} \\
CIFAR-10 / ResNet & 81.64 & 47.12 $\pm$ 12.65 & 49.55 $\pm$ 17.31 \textbf{(+2.43)} \\
CIFAR-10 / ViT & 80.63 & 64.10 $\pm$ 1.22 & 64.44 $\pm$ 1.25 \textbf{(+0.34)} \\
SST-2 / RNN & 81.19 & 80.76 $\pm$ 0.53 & 81.42 $\pm$ 0.55 \textbf{(+0.66)} \\
SST-2 / Trans. & 81.77 & 78.75 $\pm$ 0.45 & 78.43 $\pm$ 0.50 \textbf{(-0.32)} \\
SST-2 / BERT & 84.40 & 76.58 $\pm$ 0.45 & 78.12 $\pm$ 1.86 \textbf{(+1.54)} \\
Oxford-IIIT Pet / UNet & 56.41 & 38.06 $\pm$ 7.96 & 39.18 $\pm$ 9.19 \textbf{(+1.12)} \\
Oxford-IIIT Pet / MNV3 & 70.39 & 20.62 $\pm$ 1.87 & 19.92 $\pm$ 0.75 \textbf{(-0.70)} \\
Oxford-IIIT Pet / ViT & 65.74 & 57.72 $\pm$ 4.52 & 59.07 $\pm$ 1.18 \textbf{(+1.35)} \\
\bottomrule
\end{tabular}
\end{table}


\textit{Ablating the key modifications of SANE does not change its performance.} We further ablate the two key modifications of SANE, the permutation augmentation and the window size, on SST-2 / RNN and Oxford-IIIT Pet / UNet. We present our results in Table~\ref{tab:sane_ablation}. The table shows that adding permutation augmentation, using the original window size, or using both lead to similar performance to our setting on both targets. These results show that our modifications of SANE are reliable.

\begin{table}[h]
\centering
\caption{Ablation of the two key modifications of SANE, the permutation augmentation and the window size.}
\label{tab:sane_ablation}
\small
\begin{tabular}{lcccc}
\toprule
Setting & Permutation & Window Size & SST-2 / RNN & Oxford-IIIT Pet / UNet \\
\midrule
Ours & No & 128 & 81.42 $\pm$ 0.55 & 39.18 $\pm$ 9.19 \\
w/ permutation & Yes & 128 & 81.36 $\pm$ 0.43 & 38.39 $\pm$ 7.34 \\
w/ original window size & No & 64 & 81.11 $\pm$ 0.54 & 38.62 $\pm$ 6.20 \\
Original (both) & Yes & 64 & 80.76 $\pm$ 0.53 & 38.06 $\pm$ 7.96 \\
\bottomrule
\end{tabular}
\end{table}

These additional experimental results prove the validity of modifications and reliability of experiments.

\subsection{Evaluation of additional representative methods}
\label{app:ghn}

\paragraph{Evaluation of the GHN-family.} We further evaluate GHN-family, including GHN-2, GHN-3, LoGAH, and TAL, and PorTAL. These works make important advances in parameter generation, but they address different research problem from \ours. Although the GHN-family and PorTAL are outside the scope of \ours, we provide additional experiments on both. For the GHN family, we construct a small architecture set from the model families in \ours, compared with the one million architectures in DeepNets-1M, and evaluate it on image classification and image segmentation. For PorTAL, we train it on four math reasoning and twelve code generation datasets with Qwen3-1.7B and Qwen3-4B, and port it to Qwen3-8B. 

In these experiments, we select five model families from \ours for each task, CNN, ResNet, MobileNetV3, ConvNeXt, and ViT for image classification on TinyImageNet, and UNet, FCN, SegNet, LR-ASPP MobileNetV3, and ViT for image segmentation on Oxford-IIIT Pet. For each family, we build 10 variants with different depths and widths, and use 7 for training (Seen) and 3 for testing (ID test). We further add 2 deeper variants (OOD-Deep) and 2 wider variants (OOD-Wide) per family beyond the training range. 

Table~\ref{tab:ghn} shows that the GHN-family still generalizes to unseen architectures. For example, on image segmentation, LoGAH reaches 50.39\% on ID test and 50.48\% on OOD-Deep architectures, compared with 48.96\% on seen architectures, while it drops to 38.60\% on OOD-Wide architectures. In general, the GHN-family still has a gap to the trained models, which may come from this limited training setting.

\begin{table}[h]
\centering
\caption{Evaluation of the GHN family on unseen architectures. Image classification reports top-1 accuracy (\%) on TinyImageNet, and image segmentation reports mIoU (\%) on Oxford-IIIT Pet. The number of architectures in each split is shown in parentheses.}
\label{tab:ghn}
\small
\begin{adjustbox}{max width=\textwidth}
\begin{tabular}{lcccc@{\hspace{1.2em}}cccc}
\toprule
& \multicolumn{4}{c}{Image Classification} & \multicolumn{4}{c}{Image Segmentation} \\
\cmidrule(lr){2-5} \cmidrule(lr){6-9}
Method & Seen (35) & ID test (15) & OOD-Deep (10) & OOD-Wide (10) & Seen (35) & ID test (15) & OOD-Deep (10) & OOD-Wide (10) \\
\midrule
Trained models & 32.98 & 33.26 & 27.67 & 32.59 & 63.28 & 65.06 & 65.94 & 63.37 \\
GHN-2 & 15.51 & 13.28 & 11.02 & 0.64 & 48.91 & 50.26 & 48.21 & 30.49 \\
GHN-3 & 6.99 & 7.35 & 4.75 & 1.28 & 47.09 & 48.72 & 47.91 & 36.71 \\
LoGAH & 6.53 & 6.10 & 5.09 & 1.83 & 48.96 & 50.39 & 50.48 & 38.60 \\
TAL & 6.24 & 6.39 & 4.75 & 1.37 & 47.88 & 49.77 & 50.68 & 39.34 \\
\bottomrule
\end{tabular}
\end{adjustbox}
\end{table}

\paragraph{Evaluation of PorTAL.} We then train PorTAL on four math reasoning datasets and twelve code generation datasets with Qwen3-1.7B and Qwen3-4B, and port it to Qwen3-8B by training only the converter for Qwen3-8B. The results are shown in Table~\ref{tab:portal}. 
PorTAL improves the average performance on the 16 tasks from 45.70\% to 51.08\% on Qwen3-8B. These results show that PorTAL ports the adapters of the seen tasks across base LLMs, while it requires training a new latent for each new task. 

\begin{table}[h]
\centering
\caption{Evaluation of PorTAL on Qwen3-8B. PorTAL is trained on Qwen3-1.7B and Qwen3-4B and ported to Qwen3-8B by training only the converter. Base denotes Qwen3-8B without adapters.}
\label{tab:portal}
\small
\begin{tabular}{lcc}
\toprule
Task & Base & PorTAL \\
\midrule
AQuA & 35.83 & 72.05 \\
GSM8K & 79.65 & 85.88 \\
MATH & 67.60 & 60.50 \\
MathQA & 57.60 & 73.00 \\
KodCode-Apps & 42.95 & 43.40 \\
KodCode-Code\_Contests & 22.70 & 27.34 \\
KodCode-Codeforces & 23.60 & 27.63 \\
KodCode-Docs & 29.89 & 31.77 \\
KodCode-Evol & 57.37 & 61.25 \\
KodCode-Filter & 25.97 & 31.98 \\
KodCode-Leetcode & 30.27 & 32.97 \\
KodCode-Package & 60.69 & 62.63 \\
KodCode-Prefill & 58.68 & 61.56 \\
KodCode-Taco & 29.00 & 32.15 \\
KodCode-Algorithm & 51.12 & 51.64 \\
KodCode-Data\_Structure & 58.28 & 61.46 \\
\midrule
Mean (16) & 45.70 & 51.08 \\
\bottomrule
\end{tabular}
\end{table}

\subsection{Evaluation on ImageNet-1K / ViT-Base}
\label{app:imagenetvit}

We further evaluate six methods on ViT-Base with ImageNet-1K, and the results (in Table~\ref{tab:imagenet}) show consistent trends. As shown, RPG and SANE achieve 77.16\% and 54.90\% on ViT-Base, while SANE only reaches 0.49\% on the smaller ConvNeXt-Tiny with 27.97M parameters on TinyImageNet. These results are consistent with the two findings of \ours. First, larger targets are more difficult to generate. Second, architectures with more diverse layer types are more difficult to generate. Thus, although we acknowledge the model capability is developing, our settings sufficiently expose these limitations of existing methods at a lower evaluation cost.

\begin{table}[h]
\centering
\caption{Evaluation on ImageNet-1K with ViT-Base (86.6M parameters). We report top-1 accuracy (\%).}
\label{tab:imagenet}
\small
\begin{tabular}{lc}
\toprule
Method & ImageNet-1K / ViT-Base (86.6M) \\
\midrule
Trained Model & 85.36 \\
P-Diff & OOM \\
RPG & 77.16 \\
TINA & 0.10 \\
SANE & 54.90 \\
NeuroGen & 4.93 \\
\method & 17.29 \\
\bottomrule
\end{tabular}
\end{table}

\subsection{Cross-Task Generalization on LoRA Adaptation}
\label{app:lorageneral}

We extend the generalization experiments to LoRA adaptation, where we train DnD and T2L on the four math reasoning and twelve code generation datasets of \ours and evaluate them on three unseen datasets, including SVAMP~\citep{SVAMP} for math reasoning, and ECQA~\citep{ECQA} and CommonGen~\citep{lin-etal-2020-commongen} for commonsense reasoning, which are outside the training domains. We compare them with the base model, SFT on each dataset, and 5-shot in-context learning. The results are shown in Table~\ref{tab:lorageneralization}. On SVAMP, which is close to the training domains of math reasoning, both DnD and T2L improve over the base model and match or exceed SFT. For example, DnD reaches 88.67\%, compared with 85.67\% for SFT. On commonsense reasoning datasets, both DnD and T2L approach SFT on CommonGen. While on ECQA, T2L improves the base model from 35.46\% to 47.13\% but still falls behind SFT with 72.70\%. On the other hand, DnD drops below the base model to 16.45\%. These results show that LoRA generators generalize to unseen tasks close to their training domains, while generalization to distant domains remains limited. 

\begin{table}[h]
\centering
\caption{Cross-task generalization of LoRA generators on unseen datasets. DnD and T2L are trained on the four math reasoning and twelve code generation datasets of \ours.}
\label{tab:lorageneralization}
\small
\begin{tabular}{lccccc}
\toprule
Dataset & Base & DnD & T2L & SFT & 5-shot ICL \\
\midrule
SVAMP (math) & 82.67 & 88.67 & 85.00 & 85.67 & 86.67 $\pm$ 2.03 \\
ECQA (commonsense) & 35.46 & 16.45 & 47.13 & 72.70 & 57.84 $\pm$ 4.63 \\
CommonGen (commonsense) & 77.21 & 96.94 & 93.73 & 96.28 & 95.65 $\pm$ 1.46 \\
\bottomrule
\end{tabular}
\end{table}

\subsection{Amortized Training Cost}
\label{app:amortize}

\textbf{The amortized training cost supports the ``trains once, generates many'' motivation.} We use 15 LoRA adaptation datasets on Qwen3-1.7B from \ours, including three math reasoning datasets and twelve code generation datasets. We train each generator once on all 15 datasets and train one LoRA adapter on each dataset for 2 epochs for SFT. We report the one-time training cost in GPU-hours and FLOPs, and the inference cost of generating $N$ LoRA adapters with batch size 1 in seconds and FLOPs (in Table~\ref{tab:amortize}).

Table~\ref{tab:amortize} shows that, on the 15 datasets, SFT takes 11.87 GPU-hours in total while generators merely cost around 4 hours, lifting a 3 times acceleration, demonstrating that all generators require much lower training cost than SFT, with negligible inference cost for generating LoRA adapters. Taken together, these results support the ``trains once, generates many'' motivation. 

\begin{table}[h]
\centering
\caption{Amortized training cost and inference cost on 15 LoRA adaptation datasets with Qwen3-1.7B. Training reports the one-time cost of training each generator on all 15 datasets, and SFT trains one LoRA adapter on each dataset. Inference reports the cost of generating $N$ LoRA adapters with batch size 1.}
\label{tab:amortize}
\small
\begin{adjustbox}{max width=\textwidth}
\begin{tabular}{lcccc}
\toprule
& Training & \multicolumn{3}{c}{Inference} \\
\cmidrule(lr){2-2} \cmidrule(lr){3-5}
Method & 15 tasks (GPU-h) & $N=1$ (s) & $N=5$ (s) & $N=10$ (s) \\
\midrule
TINA & 3.12 & 25.8 & 129.0 & 258.0 \\
LoRAGen & 2.04 & 0.9 & 4.5 & 9.0 \\
DnD & 4.08 & 0.06 & 0.31 & 0.63 \\
T2L & 1.32 & 0.36 & 1.81 & 3.62 \\
\method & 1.59 & 0.07 & 0.34 & 0.67 \\
SFT & 11.87 & -- & -- & -- \\
\midrule
Method & 15 tasks (FLOPs) & $N=1$ (FLOPs) & $N=5$ (FLOPs) & $N=10$ (FLOPs) \\
\midrule
TINA & $1.43\times10^{17}$ & $8.07\times10^{13}$ & $4.04\times10^{14}$ & $8.07\times10^{14}$ \\
LoRAGen & $3.14\times10^{16}$ & $3.60\times10^{12}$ & $1.80\times10^{13}$ & $3.60\times10^{13}$ \\
DnD & $1.76\times10^{18}$ & $1.92\times10^{11}$ & $9.60\times10^{11}$ & $1.92\times10^{12}$ \\
T2L & $1.62\times10^{17}$ & $1.85\times10^{11}$ & $9.25\times10^{11}$ & $1.85\times10^{12}$ \\
\method & $2.54\times10^{16}$ & $2.34\times10^{11}$ & $1.17\times10^{12}$ & $2.34\times10^{12}$ \\
SFT & $5.93\times10^{18}$ & -- & -- & -- \\
\bottomrule
\end{tabular}
\end{adjustbox}
\end{table}

\subsection{Cross-Task Generalization Settings}
\label{app:crosstask}

\subsubsection{Dataset Preparation}
We construct three settings to evaluate cross-task generalization, each varying in how densely the conditioning space is covered during training.

\paragraph{CIFAR-10 Binary Pairs.}
Following TINA~\cite{tina}, we form 45 binary classification tasks from all $\binom{10}{2}$ class pairs in CIFAR-10. Target networks are trained from scratch with 50 checkpoints per task across 5 random seeds. We hold out 3 unseen pairs (\{bird, deer\}, \{bird, horse\}, \{dog, horse\}) and use the remaining 42 pairs as seen tasks. Each class label appears in only nine training tasks, providing sparse conditioning supervision.

\paragraph{Mini-ImageNet 10-way.}
We use stratified sampling to select 1050 10-way subsets from Mini-ImageNet, ensuring each class appears the same number of times across sampled tasks. 1000 subsets are used as seen and 50 are held out as unseen. Target networks are trained from scratch following the same protocol as Binary Pairs.

\paragraph{Binary Subset CIFAR-10.}
We follow the protocol introduced in RPG~\citep{rpg} and reuse its released checkpoints. The generation target is the classification head of a ViT-Tiny~\citep{vit} attached to a frozen ImageNet-pretrained backbone. Each task corresponds to a binary classification defined by which CIFAR-10 classes form the positive class, e.g., \{cat, dog\} versus the rest, or \{airplane, ship, truck, automobile\} versus the rest. Excluding the all-zero and all-one cases, this yields 1022 distinct tasks, of which 1002 are seen and 20 are held out as unseen. Each CIFAR-10 class appears in roughly half of the 1002 training tasks, providing dense conditioning supervision.


\subsection{Ablation Study}
\label{app:add_ab_study}

\begin{table*}[h!]
\centering
\caption{
\textbf{Ablation study across four settings.}
We ablate the main design components of TokenVAE on four representative settings: image classification (CIFAR-10 with MobileNetV3), image segmentation (MobileNetV3-Seg), multimodal LoRA adaptation (Qwen-VL), and text classification (SST-2 with BertMini).
Tokenization denotes per-layer tokenization with structured positional encoding;
masked reconstruction computes the MSE only over real weight elements, excluding padding;
BN reparameterization applies the log-pivot transform to BatchNorm statistics.
BN reparameterization is only applicable to architectures with BatchNorm running statistics, and is marked ``--'' otherwise.
The final row is the full TokenVAE.
}
\label{tab:add_ablation}
\small
\setlength{\tabcolsep}{4.5pt}
\renewcommand{\arraystretch}{1.15}
\begin{adjustbox}{max width=\textwidth}
\begin{tabular}{ccc cc cc cc cc}
\toprule
\multicolumn{3}{c}{\textbf{Component}}
& \multicolumn{2}{c}{\textbf{CIFAR-10 + MobileNetV3}}
& \multicolumn{2}{c}{\textbf{MobileNetV3-Seg}}
& \multicolumn{2}{c}{\textbf{Qwen-VL LoRA}}
& \multicolumn{2}{c}{\textbf{SST-2 + BertMini}} \\
\cmidrule(lr){1-3}\cmidrule(lr){4-5}\cmidrule(lr){6-7}\cmidrule(lr){8-9}\cmidrule(lr){10-11}
\textbf{Tokenization}
& \textbf{Masked}
& \textbf{BN}
& \textbf{Recon.}$\downarrow$ & \textbf{Acc.}$\uparrow$
& \textbf{Recon.}$\downarrow$ & \textbf{mIoU.}$\uparrow$
& \textbf{Recon.}$\downarrow$ & \textbf{Acc.}$\uparrow$
& \textbf{Recon.}$\downarrow$ & \textbf{Acc.}$\uparrow$ \\
\midrule
$\times$      & $\checkmark$ & $\checkmark$
              & 0.5378 & 10.00 & NaN     & 9.53   & 0.5332 & 67.14 & 0.00005 & 84.93 \\
$\checkmark$ & $\times$      & $\checkmark$
              & 0.0003 & 51.84 & 0.0001  & 9.53   & 0.5273 & 82.16 & 0.00004 & 85.07 \\
$\checkmark$ & $\checkmark$ & $\times$
              & 0.0004 & 10.55 & 0.0001  & 57.61  & 0.5273 & 81.97 & 0.0004      & 85.14    \\
\midrule
\rowcolor{blue!10}
$\checkmark$ & $\checkmark$ & $\checkmark$
              & 0.0004 & 93.24 & 0.0001  & 59.85  & 0.5273 & 81.97 & 0.00004 & 85.14 \\
\bottomrule
\end{tabular}
\end{adjustbox}
\end{table*}
\paragraph{Summary.}
Table~\ref{tab:add_ablation} reports the experiment results of ablation study. Tokenization is the most critical component, causing collapse on CIFAR-10 MobileNetV3 (93.24\% to 10.00\%) and segmentation (59.85\% to 9.53\%) when removed. BN reparameterization is equally important for architectures with BatchNorm, dropping CIFAR-10 MobileNetV3 to 10.55\%, but has no effect on models without BatchNorm such as Qwen-VL and BERT. Masked reconstruction matters most for full weight generation with heterogeneous layers, where padding tokens are prevalent, but has negligible effect on LoRA adaptation where token lengths are uniform. Each component addresses a different structural challenge in parameter generation.

\subsection{Prompt Conditioning Analysis}
\label{app:prompt-conditioning}

We further evaluate whether prompt-conditioned generators respond to the semantic content of
the conditioning prompt rather than merely reproducing a fixed architecture--dataset association.
We train a single generator over four tasks with matched target parameter dimensionality:
CNN on CIFAR-10, CNN on SVHN, MLP on MNIST, and MLP on Fashion-MNIST.
At inference, we generate parameters using the prompt for each task and evaluate the resulting
model on all four downstream tasks.

Table~\ref{tab:prompt-conditioning} reports the results for TINA and \method.
For both methods, the generated model achieves its highest performance on the task specified
by the conditioning prompt in all four cases. Replacing the correct prompt with a mismatched
task prompt substantially degrades performance, while random text fails to specialize the
generated parameters to any of the known tasks. These results indicate that the conditioning
signal affects which task-specific parameters are generated rather than acting only as an
identifier for a fixed checkpoint pool.

\begin{table}[h]
\centering
\small
\setlength{\tabcolsep}{5pt}
\caption{Prompt-conditioning analysis. Each row specifies the task used to condition parameter
generation, while columns report downstream evaluation accuracy (\%). Bold denotes the
corresponding prompted task.}
\label{tab:prompt-conditioning}

\begin{tabular}{llrrrr}
\toprule
\textbf{Method} & \textbf{Generation prompt} &
\textbf{CIFAR-10} & \textbf{SVHN} & \textbf{MNIST} & \textbf{Fashion} \\
\midrule

\multirow{4}{*}{TINA}
& CNN / CIFAR-10
& \textbf{37.6} & 12.0 & 6.2 & 12.1 \\
& CNN / SVHN
& 8.3 & \textbf{73.0} & 7.9 & 7.9 \\
& MLP / MNIST
& 8.9 & 6.2 & \textbf{95.5} & 6.3 \\
& MLP / Fashion-MNIST
& 10.0 & 6.7 & 11.2 & \textbf{80.3} \\
\midrule

\multirow{4}{*}{\method}
& CNN / CIFAR-10
& \textbf{46.4} & 13.2 & 5.8 & 11.1 \\
& CNN / SVHN
& 7.8 & \textbf{73.8} & 10.5 & 12.8 \\
& MLP / MNIST
& 10.0 & 15.9 & \textbf{96.8} & 8.8 \\
& MLP / Fashion-MNIST
& 10.0 & 6.7 & 10.5 & \textbf{83.0} \\

\bottomrule
\end{tabular}
\end{table}

We additionally summarize the effect of prompt perturbation in
Table~\ref{tab:prompt-perturbation}. \textit{Correct} uses the prompt corresponding to the
evaluation task, \textit{Mismatch} uses a prompt from another known task, and
\textit{Random text} replaces the task description with unrelated text.

\begin{table}[h]
\centering
\small
\setlength{\tabcolsep}{8pt}
\caption{Average accuracy (\%) under different conditioning inputs across the four tasks.}
\label{tab:prompt-perturbation}
\begin{tabular}{lrrr}
\toprule
\textbf{Method} & \textbf{Correct} & \textbf{Mismatch} & \textbf{Random text} \\
\midrule
TINA & 71.95 & 9.15 & 20.93 \\
\method  & 74.79 & 11.44 & 26.55 \\
\bottomrule
\end{tabular}
\end{table}

\begin{table}[h]
\centering
\footnotesize
\caption{\textbf{Generated LoRA adapters against few-shot in-context learning.} Base + ICL prompts the base model with few-shot demonstrations and no adapter. Best generation reports the best method in Table~\ref{tab:paramgen_mllm_rl} for each target. Trained LoRA is the adapter obtained by fine-tuning.}
\label{tab:icl}
\begin{tabular}{l cc cc c c}
\toprule
\multirow{2}{*}{\textbf{Method}} & \multicolumn{2}{c}{GSM8K} & \multicolumn{2}{c}{HumanEval} & ScienceQA & MMMU \\
\cmidrule(lr){2-3}\cmidrule(lr){4-5}\cmidrule(lr){6-6}\cmidrule(lr){7-7}
& Llama & Qwen3 & Llama & Qwen3 & Qwen3VL & Qwen3VL \\
\midrule
Base + few-shot ICL   & 4.80  & 69.60 & 9.09  & 36.36 & 70.96 & 30.00 \\
Best generation       & 57.83 & 78.27 & 35.13 & 62.93 & 91.65 & 42.13 \\
Trained LoRA          & 59.07 & 77.98 & 32.32 & 51.22 & 92.23 & 41.78 \\
\bottomrule
\end{tabular}
\end{table}

\begin{table*}[h!]
\centering
\caption{\textbf{Full parameter generation performance on saturated benchmarks: MNIST and AG-NEWS.} Top-1 accuracy (\%, $\uparrow$). MNIST and AG-NEWS represent easier image and text classification benchmarks where most generation methods approach the base model performance, providing limited discriminative signal. Detailed analysis on the harder benchmarks is provided in the main text. \textbf{n/a} marks settings that require substantial per-architecture engineering. CNN, ResNet, ViT, and MNV3 in MNIST refer to their mini variants; Transformer and BERT in AG-NEWS refer to their mini variants. Trainable parameters of text models exclude embedding layers. \textbf{Bold} and \underline{underline} mark the best and second-best results among generation methods.}
\label{tab:paramgen_appendix_easy}
\setlength{\tabcolsep}{3pt}
\renewcommand{\arraystretch}{1.15}
\newcolumntype{C}[1]{>{\centering\arraybackslash}p{#1}}
\begin{adjustbox}{max width=\textwidth}
\begin{tabular}{l *{8}{C{1.3cm}}}
\toprule
\multirow{2}{*}{Method} 
& \multicolumn{4}{c}{MNIST (Image Classification)} 
& \multicolumn{4}{c}{AG-NEWS (Text Classification)} \\
\cmidrule(lr){2-5}\cmidrule(lr){6-9}
& CNN 
& ResNet 
& ViT
& MNV3
& MLP 
& RNN 
& Transformer
& BERT \\
\midrule
\rowcolor{gray!10}
Trainable Params (M)
& 0.003 & 0.172 & 0.268 & 4.215
& 0.009 & 0.009 & 0.794 & 3.226 \\
\rowcolor{gray!10}
Base Model
& 94.83 & 99.49 & 98.75 & 96.39
& 91.21 & 89.55 & 92.72 & 92.80 \\
\midrule
\rowcolor{gray!5}
\multicolumn{9}{l}{\textsc{Diffusion-based}} \\
\midrule
P-Diff 
& \underline{94.57} & 94.75 & 94.04 & 9.80
& 87.60 & 86.61 & 86.67 & 25.00 \\
RPG
& \textbf{94.80} & 98.22 & \underline{97.96} & \underline{83.79}
& 88.31 & \underline{88.95} & \textbf{91.82} & \underline{89.18} \\
D2NWG
& 39.66 & 32.40 & 34.95 & 9.74
& 69.86 & 77.30 & 66.48 & 61.66 \\
TINA
& 94.20 & \textbf{99.34} & \textbf{98.15} & 10.29
& \underline{90.27} & 87.45 & 91.40 & 44.78 \\
\midrule
\rowcolor{gray!5}
\multicolumn{9}{l}{\textsc{Hypernet-based}} \\
\midrule
SANE
& 93.21 & 68.71 & 95.86 & 18.27
& \textbf{91.11} & 88.77 & 90.67 & 90.96 \\
HyperTransformer
& 93.69 & \textbf{99.34} & \textbf{n/a} & \textbf{n/a}
& \ding{55} & \ding{55} & \ding{55} & \ding{55} \\
\midrule
\rowcolor{gray!5}
\multicolumn{9}{l}{\textsc{LLM-conditioned}} \\
\midrule
NeuroGen
& 12.98 & 11.35 & 26.02 & 12.21
& 84.81 & 78.24 & 19.83 & 25.19 \\
\rowcolor{blue!12}
\method
& 94.41 & \underline{98.92} & 97.37 & \textbf{88.38}
& 89.11 & \textbf{89.13} & \underline{91.74} & \textbf{91.32} \\
\bottomrule
\end{tabular}
\end{adjustbox}
\end{table*}

\end{document}